\pdfoutput=1
\documentclass{article}
\usepackage{preprint,times}

\usepackage{amsmath,amsfonts,bm}

\def\eqref#1{equation~\ref{#1}}

\def\1{\bm{1}}

\DeclareMathAlphabet{\mathsfit}{\encodingdefault}{\sfdefault}{m}{sl}
\SetMathAlphabet{\mathsfit}{bold}{\encodingdefault}{\sfdefault}{bx}{n}

\usepackage{xcolor}
\definecolor{ureateal}{HTML}{267C80}
\definecolor{ureagray}{HTML}{7A8793}
\definecolor{ureagold}{HTML}{B58139}

\usepackage[colorlinks=true,linkcolor=ureateal,citecolor=ureateal,urlcolor=ureateal]{hyperref}
\usepackage{url}
\usepackage{graphicx}
\usepackage{booktabs}
\usepackage{algorithm}
\usepackage{algpseudocode}
\usepackage{tabularx}
\DeclareUnicodeCharacter{00B9}{\textsuperscript{1}}
\usepackage[section]{placeins}
\usepackage{tikz}
\usetikzlibrary{arrows.meta,positioning,calc}
\usepackage{pgfplots}
\pgfplotsset{compat=1.18}
\pgfplotsset{
  urea axis/.style={
    axis x line*=bottom,axis y line*=left,y axis line style={draw=none},
    tick style={draw=none},axis line style={black!45,line width=.4pt},
    tick label style={font=\sffamily\footnotesize,text=black!80},
    yticklabel style={align=right},
    xlabel style={font=\sffamily\footnotesize,text=black!80},
    title style={font=\sffamily\small\bfseries,text=black!85},
    xmajorgrids=true,grid style={black!9,line width=.3pt},
    clip=false,
  },
  urea horizontal/.style={
    urea axis,
    xmin=0,xmax=100,xtick={0,20,40,60,80,100},
    xbar,/pgf/bar width=8pt,/pgf/bar shift=0pt,
    nodes near coords={\pgfmathprintnumber[fixed,precision=2,zerofill]{\pgfplotspointmeta}},
    every node near coord/.append style={font=\sffamily\footnotesize,anchor=west,xshift=2pt,text=black!85},
    point meta=x,
  },
}

\graphicspath{{figures/}}
\newcommand{\FullFone}{89.73}
\newcommand{\DirectFone}{62.53}
\newcommand{\DirectGain}{27.21}

\newcommand{\MediumFone}{16.70}
\newcommand{\SmilesAccuracy}{89.00}
\newcommand{\SmilesGain}{13.40}
\newcommand{\FigureFone}{75.24}
\newcommand{\RgroupFone}{73.98}
\newcommand{\FigureSoftFone}{78.47}

\newcommand{\DirectCILow}{11.62}
\newcommand{\DirectCIHigh}{49.87}
\newcommand{\DirectLOOLow}{23.61}
\newcommand{\DirectLOOHigh}{32.03}
\newcommand{\DirectPaperWins}{13}

\newcommand{\urea}{\textup{\textsc{Urea}}}
\newcommand{\ureafoot}{\urea{} (UREA Reaction Extracting Agent)\footnote{The name recalls W\"ohler's 1828 synthesis of urea~\citep{wohler1828}.}}

\title{UREA: Read Like a Chemist, Commit Like a Compiler}

\author{Minzhou Li$^{1}$, Shuntao Yao$^{1,\dagger}$, Jinze Liu$^{1,\dagger}$, Qi Yang$^{2,*}$, Sanzhong Luo$^{1,*}$ \\
$^{1}$Tsinghua University \\
$^{2}$Haihe Laboratory of Sustainable Chemical Transformations \\
{\small\normalfont Correspondence: yangqi@hlsct.cn, luosz@tsinghua.edu.cn}}
\authornote{\dagger}{Equal contribution.}
\authornote{*}{Corresponding authors.}

\begin{document}

\maketitle

\begin{abstract}
Chemical synthesis papers distribute reaction details across schemes, tables, captions, and experimental procedures, making faithful automated extraction difficult.
We present UREA (UREA Reaction Extracting Agent), an agentic framework for whole-document multimodal reading.
A general-purpose vision-language model cross-references figures with text, inspects local regions at will, and maintains a shared compound ledger, while a deterministic chemistry compiler resolves these definitions into structured records.
The workflow combines one-label-one-structure authoring, structural validation, evidence pointers, and count reconciliation---checking final records against an upfront inventory to detect silent truncation when a model outputs valid syntax for only a subset of a paper's reactions.
Rather than forcing rigid single-pass extraction, UREA keeps source interpretation flexible while making record commitment explicit and verifiable.
After auditing and correcting the benchmark's reference annotations, UREA achieves state-of-the-art 89.73 structure-matching F1 on whole-document reaction extraction.
The framework transfers across model families and agent harnesses, with ablations showing that reasoning effort drives the largest performance variation.
When adapted via task-specific prompts to standalone molecular recognition, the same reader outperforms MinerU.Chem under image-based review across 500 development images.
These results demonstrate how pairing flexible multimodal reading with a compilable, checkable workspace improves faithfulness in document-grounded extraction.

\end{abstract}

\section{Introduction}
\label{sec:intro}
In organic synthesis papers, three rows in a reaction scheme can represent five distinct experiments, two table entries can share an identical yield while using different substrates and products, and a single intermediate can appear in both an executed control and a proposed mechanism~\citep{yang2023selective,lindman2023twochamber,zhang2023tfoh}.
Even perfect molecular recognition leaves the core question unresolved: \emph{what reactions were actually run?}
Recovering a reliable dataset requires reconciling these cross-modal relationships across schemes, tables, captions, and procedures.

\begin{figure}[t]
\centering
\includegraphics[width=\linewidth]{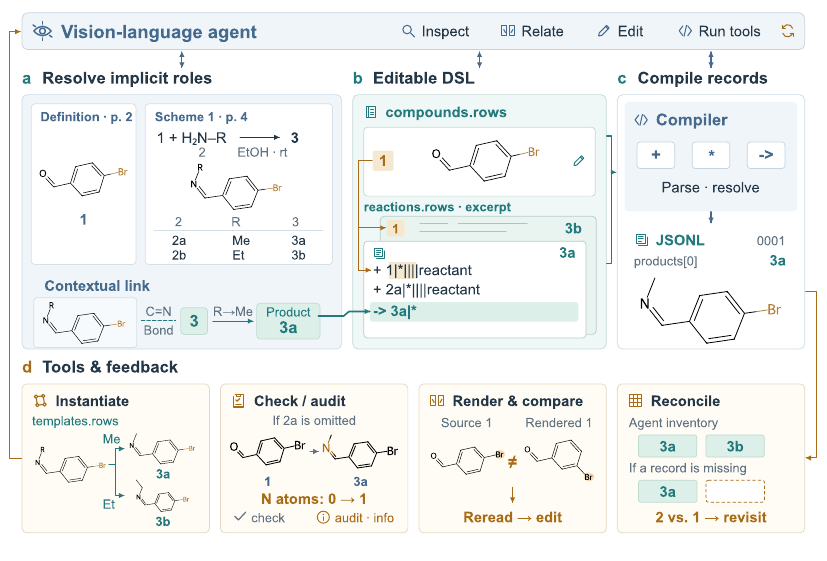}
\caption{\textbf{Read like a chemist, commit like a compiler.}
A single agent connects paper evidence to an editable reaction workspace.
It resolves implicit roles from context (a), maintains shared compound definitions and reaction blocks (b), and compiles them into records (c).
Tools support template instantiation, chemical auditing, visual comparison, and inventory reconciliation (d).
The audit highlights an unexplained nitrogen atom if amine \textbf{2a} is omitted.}
\label{fig:architecture}
\end{figure}

We present \ureafoot{}, an agentic framework built around maintaining a shared, compilable reaction workspace throughout document reading.
A vision-language agent first inventories expected experiments by source group, then authors shared compound definitions and experiment-specific reaction blocks.
A deterministic compiler resolves cross-references into structured records, while chemical checks and rendered structures provide feedback for inspecting the source and revising the workspace.
The agent updates the relevant definitions or records, recompiles, and reconciles the final output against its initial inventory (Figure~\ref{fig:architecture}).

Organizing extraction around a compilable workspace makes reading decisions reusable and locally revisable.
Because each compound label maps to a single shared definition, correcting a structure once automatically updates every referencing record upon recompilation.
Reusable scaffolds further streamline substituent series, while visual render-backs and upfront experiment inventories guide targeted corrections---letting the VLM focus on interpreting evidence while deterministic tools enforce structural consistency.

Chemical information extraction has progressed from rule-based text mining to structured extraction with large language models~\citep{swain2016chemdataextractor,dagdelen2024structured,schillingwilhelmi2025texttoinsight}.
More recent multimodal systems link figures with procedural text~\citep{fan2024openchemie,leong2025mermaid,li2026reactionseek}, and agentic frameworks introduce shared dictionaries and persistent memory~\citep{chen2025chemminer,chen2025chemeagle}.
We focus on the authoring interface between reading and commitment: an editable, compilable workspace that the agent can inspect and revise within a single session.

On a 19-article benchmark with audited references, \urea{} reaches \FullFone{} F1 compared to \DirectFone{} for direct reading under the same model, harness, and reasoning setting, with similar precision and substantially higher recall.
Three real execution traces further illustrate how the agent resolves experiment boundaries and substituent branches, and additional ablations isolate the effects of workflow instructions, input scope, and model--harness deployments.

Our main contributions are:
\begin{itemize}
  \item \textbf{A compilable workspace for agentic reaction extraction.}
  We structure multimodal reading around shared compound definitions, reusable scaffolds, and editable reaction blocks, linking source-guided feedback with deterministic compilation and inventory reconciliation.
  \item \textbf{An audited benchmark and decision-level evaluation.}
  We audit and correct the benchmark's reference annotations against executed source experiments, and evaluate how workspace mechanisms govern extraction accuracy through same-backbone controls, ablations, and execution case studies.
\end{itemize}

\section{Related Work}
\label{sec:related}
\paragraph{Multimodal document extraction.}
Several systems extract synthesis records across text, tables, and figures.
OpenChemIE aligns reaction conditions, resolves molecular coreferences, and reconstructs substrate-scope variants across modalities~\citep{fan2024openchemie}.
MERMES applies multimodal models to electrosynthesis mining~\citep{leong2024electrosynthesis}, while MERMaid pairs footnote-aware record updates with schema-guided graph construction~\citep{leong2025mermaid}, and ReactionSeek integrates prompted extraction with chemical name resolution and standardization~\citep{li2026reactionseek}.
Recent agentic readers introduce persistent state and iterative revision: ChemMiner uses a shared coreference dictionary with conflict-driven revisiting before assembling JSON records~\citep{chen2025chemminer}, ChemEAGLE coordinates specialist agents and tools through planning and action observers~\citep{chen2025chemeagle}, and AgentCAT relies on evidence collection and review-driven re-extraction for catalytic reactions~\citep{yang2026agentcat}.
\urea{} differs in its authoring interface: the agent maintains a single-session, compilable workspace of shared chemical definitions and reaction blocks.
Editing a shared definition propagates deterministically to every referencing record upon recompilation, while an upfront source-group inventory guides coverage reconciliation---allowing the VLM to focus on interpreting evidence while deterministic tools handle record construction and verification.

\paragraph{Structured and executable representations.}
Formalizing extraction targets into schemas or grammars helps enforce structural validity.
LLM-NERRE extracts scientific entities and relations into user-defined schemas~\citep{dagdelen2024structured}, whereas Code4Struct and GoLLIE leverage Python class definitions and generated instances for structured prediction~\citep{wang2023code4struct,sainz2024gollie}.
In chemistry, CMDL encodes experimental data in a domain-specific language with compiler checks and JSON export~\citep{park2023cmdl}.
Constrained decoding frameworks such as PICARD and grammar-guided generation restrict outputs to valid syntactic continuations~\citep{scholak2021picard,geng2023grammar}, a strategy RxnScribe adapts to enforce reaction-sequence grammars~\citep{qian2023rxnscribe}.
Solver- and verifier-in-the-loop methods further refine formal outputs iteratively, including Logic-LM for logical formulations~\citep{pan2023logiclm}, CLAIRify for repairing generated XDL~\citep{yoshikawa2023clairify}, and ACRA for combining XDL validation with procedure comparison and execution simulation~\citep{pagel2026acra}.

\paragraph{Agents, execution feedback, and interfaces.}
Tool-using agent frameworks such as ReAct~\citep{yao2023react} and CodeAct~\citep{wang2024codeact} interleave reasoning with executable actions, a paradigm extended to chemical reasoning and laboratory automation by ChemCrow and Coscientist~\citep{bran2024chemcrow,boiko2023coscientist}.
Work on agent interfaces and tool-guided revision highlights the importance of structured editing interfaces and execution feedback, as seen in SWE-agent~\citep{yang2024sweagent}, Self-Debugging~\citep{chen2024selfdebug}, and CRITIC~\citep{gou2024critic}.
Visual verification provides a complementary signal: Design2Code compares rendered UI outputs against target screenshots during revision~\citep{si2025design2code}, and VERDICT applies re-rendering alongside cross-recognizer consensus to verify chemical structures~\citep{guan2026verdict}.
\urea{} unifies these diagnostic and visual feedback channels over a single editable workspace, turning discrepancies directly into local definition edits, targeted source re-inspection, and recompilation.

\paragraph{Recognition and symbolic reconstruction.}
Optical chemical structure recognition (OCSR) models such as DECIMER~\citep{rajan2023decimer} and MolScribe~\citep{qian2023molscribe} recover molecular graphs from isolated depictions, while ReactionDataExtractor and its successor parse entities and reaction arrows within schemes~\citep{wilary2021reactiondataextractor,wilary2023reactiondataextractor}.
Sequence- and LVLM-based parsers---including RxnScribe~\citep{qian2023rxnscribe}, RxnIM~\citep{chen2025rxnim}, and RxnCaption, which uses bounding-box and index visual prompts~\citep{song2026rxncaption}---reformulate diagram parsing as structured captioning or sequence generation.
To handle Markush structures and R-group tables, ChemSchematicResolver, RGReco, and MarkushGrapher-2 link chemical scaffolds with substituent labels~\citep{beard2020chemschematicresolver,xiang2026rgreco,strohmeyer2026markushgrapher2}, while MinerU.Chem connects recognized molecules and reactions via shared identifiers and document coordinates~\citep{yang2026mineruchem}.
\urea{}'s render-back inspection complements these visual parsers: instead of relying on an external detector at test time, it re-renders the agent's own compiled structures for direct visual audit against the source figure.

\paragraph{Chemical text and reaction extraction.}
Text-focused extraction has evolved from early text-mining systems such as ChemicalTagger~\citep{hawizy2011chemicaltagger} and ChemDataExtractor~\citep{swain2016chemdataextractor} to sequence-to-sequence action translation~\citep{vaucher2020actions} and neural extractors like ChemRxnExtractor~\citep{guo2022chemrxnextractor}, ReactIE~\citep{zhong2023reactie}, and Reaction Miner~\citep{zhong2023reactionminer}.
More recent LLM pipelines extract structured fields from synthesis procedures and patents~\citep{ai2024extracting,vangala2024patentextraction,kumari2025reactionmining}, alongside domain-specific workflows for heterogeneous catalysis (CatMiner; \citealp{walls2025catminer}) and materials synthesis (MaterialBrain; \citealp{yang2026materialbrain}).
Patent-derived resources include large-scale reaction datasets such as DianShi-RxnDB and USPTO-derived corpora~\citep{zhang2026dianshirxndb,lowe2017uspto}, as well as ChEMU's annotated benchmark for named entity recognition and event extraction~\citep{he2020chemu}.
\urea{} enforces consistency \emph{during} reading at the document level, serving as a high-fidelity front end that reconciles textual procedures with visual schemes and tables.

\section{Method}
\label{sec:method}
\urea{} operates through a four-stage loop: \emph{inventory $\to$ author $\to$ compile/check $\to$ inspect/revise}.
Starting with an upfront experiment count per source group, the agent authors shared compound definitions and reaction blocks, compiles them into structured records, and uses tool feedback to re-inspect the source and refine the workspace (Figure~\ref{fig:architecture}).
It iterates over compilation and revision until the final records reconcile with the initial inventory.

For instance, in Scheme~1 of \citet{lindman2023twochamber}, the initial workspace omitted the \emph{O-tert}-butyl groups on substrate \textbf{2i} and product \textbf{3i}.
Because the resulting free-hydroxyl structures were chemically valid, rule-based checks reported zero errors; however, side-by-side visual comparison against the source figure exposed the missing protecting groups.
Updating both shared definitions, recompiling, and re-inspecting resolved the discrepancy in the affected reaction record.
Appendix~\ref{app:additional-case} traces these workspace edits to the final output, and Figure~\ref{fig:renderback-revision} shows the before-and-after tool renderings.

\subsection{Task and workspace overview}
\label{sec:method-task}
\label{sec:method-reading}

Given a paper $D$, the goal is to recover all executed chemical reactions reported in its main-text PDF across schemes, tables, captions, and experimental procedures.
Optimization trials, failed runs, and scale-up experiments are recorded as distinct entries, whereas proposed reaction mechanisms and retrosynthetic plans are excluded.
Each record preserves sequential operations along with their reported products, with any explicitly isolated intermediate defining a new record boundary.

The workspace $W=(L,T,B)$ decouples canonical compound identities in a ledger $L$, reusable scaffolds in a template ledger $T$, and experiment-specific reaction blocks $B$.
A single persistent agent session maintains these three components while reading the document.
As outlined in Algorithm~\ref{alg:reaction-compilation}, incoming evidence and tool diagnostics govern whether the agent inspects a new source region, edits a workspace file, instantiates structures from a template, or validates current records---for example, combining a substituent label from a table with a core scaffold and caption notes elsewhere on the page.

\begin{algorithm}[t]
\caption{Evidence-guided reaction compilation}
\label{alg:reaction-compilation}
\begin{algorithmic}[1]
\Require Paper $D$
\State Initialize workspace $W=(L,T,B)$ and observation history $H$
\Repeat
    \State $a \gets \operatorname{Reader}(D,W,H)$
    \State \textbf{Dispatch the selected action} $a$:
    \State \quad\textsc{Inspect}: read a selected source region
    \State \quad\textsc{Edit}: revise compound definitions, templates, or reaction blocks
    \State \quad\textsc{Instantiate}: construct structures from a template and substitution map
    \State \quad\textsc{Compile}: resolve $(L,B)$ into records or return diagnostics
    \State \quad\textsc{Review}: inspect structural, visual, or inventory feedback
    \State Retain observations and diagnostics in $H$
\Until{the reader completes final review and inventory reconciliation}
\State \Return compiled reaction records
\end{algorithmic}
\end{algorithm}

\subsection{A compilable reaction language}
\label{sec:method-representation}

To separate human- and agent-readable authoring from downstream data serialization, \urea{} uses a line-oriented domain-specific language (DSL)~\citep{park2023cmdl,vaucher2020actions}.
Line prefixes make experimental structure explicit and locally editable: \texttt{@} opens a source-linked record, \texttt{+} adds a chemical component, \texttt{\string~} specifies reaction conditions, and \texttt{->} declares products, while \texttt{--} separates ordered steps within a multi-step experiment.
The snippet below encodes the reaction shown in Figure~\ref{fig:architecture}:

\medskip
\noindent\begin{minipage}[t]{0.43\linewidth}
\textbf{Compound definitions $L$}
{\small\fontencoding{T1}\selectfont
\begin{verbatim}
1 | | O=Cc1ccc(Br)cc1
2a | | CN
3a | | CN=Cc1ccc(Br)cc1
\end{verbatim}}
\end{minipage}\hfill
\begin{minipage}[t]{0.54\linewidth}
\textbf{Reaction block $B$}
{\small\fontencoding{T1}\selectfont
\begin{verbatim}
@ scheme1 page:4
+ 1|*||||reactant
+ 2a|*||||reactant
+ |CCO|EtOH|||solvent
~ temp: rt
-> 3a|*
\end{verbatim}}
\end{minipage}
\medskip

Each component row separates intrinsic molecular identity---label, SMILES~\citep{weininger1988smiles}, and name---from experiment-specific amounts, concentrations, and roles.
Conditions, yields, and selectivities preserve source phrasing, while unmentioned fields remain blank.
Modifying a reagent or condition therefore requires only a single-line edit, leaving serialization to the compiler.

\subsection{Shared definitions and chemical construction}
\label{sec:method-construction}

\paragraph{Resolve once, reuse across records.}
Within a reaction block, a structure slot specifies either an inline SMILES string $s$ or a \texttt{*} pointer referencing label $\ell$ in ledger $L$:
\begin{equation}
\operatorname{resolve}_{L}(\ell,s)=
\begin{cases}
L[\ell].\mathrm{smiles}, & s=\texttt{*},\\
s, & \text{otherwise}.
\end{cases}
\label{eq:ledger-resolution}
\end{equation}
Compilation $\mathcal{C}(L,B)$ evaluates these pointers, validates syntax and reaction roles, and emits structured records, flagging duplicate ledger labels or unresolved references with line-level diagnostics.
Every reference to compound \textbf{1} thus resolves to a single canonical definition; correcting that entry automatically updates all dependent records upon recompilation, making cross-record consistency an intrinsic property of the representation.

\paragraph{Construct paired structures from shared scaffolds.}
Given substrate and product scaffold templates $T_s,T_p$ and a row-specific substitution map $\sigma_i$, the instantiation tool generates paired molecules via
\begin{equation}
\bigl(G_i^s,G_i^p\bigr)=
\bigl(\operatorname{Inst}(T_s,\sigma_i),\operatorname{Inst}(T_p,\sigma_i)\bigr).
\label{eq:paired-instantiation}
\end{equation}
After the agent identifies the core scaffolds, attachment points, and R-group fragments from the source~\citep{beard2020chemschematicresolver,xiang2026rgreco}, the tool stitches the molecular graphs, strips attachment placeholders, and sanitizes valences.
Applying the same $\sigma_i$ guarantees aligned substitutions across reactants and products, while irregular entries that deviate from the core scaffold can still be authored directly.

\subsection{Evidence-guided refinement}
\label{sec:method-verification}

Tool diagnostics guide iterative refinement through three complementary verification views that anchor workspace records back to source evidence~\citep{chen2024selfdebug}.

\paragraph{Structural and cross-record feedback.}
RDKit validation~\citep{rdkit} verifies molecular parseability and valence sanity, while a cross-record audit flags conflicting label identities, duplicate entries, and atom- or scaffold-conservation anomalies.
Guided by these flags, the agent revisits the source to fix erroneous definitions while intentionally preserving valid repeats such as condition-screening trials.

\paragraph{Visual feedback.}
Render-back sheets depict compiled molecules alongside their workspace labels, exposing subtle stereochemical or substituent-position discrepancies against the source figure.
The agent compares these renderings side-by-side with the original scheme, localizes mismatches, and edits the workspace before recompiling.

\paragraph{Coverage feedback.}
For each source group $g$, the agent checks the emitted record count $n_g^{\mathrm{out}}$ against its upfront inventory $n_g^{\mathrm{inv}}$.
Any discrepancy directs the agent back to the corresponding figure or table to reconcile the experiments, concluding the session with a final review and per-source count summary (full tool interfaces are detailed in Appendix~\ref{app:implementation}).

\section{Evaluation}
\label{sec:eval}
We first evaluate whole-document extraction and examine the reading decisions behind the scores, then test how the framework generalizes across input scopes and model--harness deployments.

\subsection{Experimental setup}
\label{sec:eval-setup}

\paragraph{Document-level benchmark.}
Our primary benchmark comprises 19 main-text chemistry PDFs from OpenChemIE's document dataset, which was also used to evaluate ChemEAGLE~\citep{fan2024openchemie,chen2025chemeagle}.
Extraction targets all executed reactions defined in Section~\ref{sec:method-task}, where each reference corresponds to a distinct executed experiment: repeated depictions of the same reaction share one reference, whereas separate optimization trials remain distinct.
We audited the original database records against the source papers to fix reaction boundaries, correct structures, and recover omitted experiments, yielding a reconciled inventory of 1,198 executed experiments from the original 2,149 entries across all 19 PDFs (Appendix~\ref{app:evaluation}).

\paragraph{Metric.}
Using ChemEAGLE's released matcher, predictions are paired one-to-one with references via canonicalized reactant and product multisets, and we report corpus-level precision, recall, and F1 (\%).
Stereochemistry is stripped during matching, and because D1 references omit condition molecules, the scorer's soft and hard branches yield identical values; missing predictions remain in the reference denominator.
While D1 evaluates reaction structures and document coverage, D2 additionally requires matching drawn condition molecules.
Because the multimodal benchmarks used here do not jointly score yields, operation order, and free-text conditions, we complement structural metrics with source-linked case studies of experiment boundaries, reagent selection, and step ordering (Section~\ref{sec:cases}; Appendix~\ref{app:metrics} contrasts this scope with text-only benchmarks).
All systems use identical adapter settings (Appendix~\ref{app:evaluation}).

\paragraph{Systems and execution.}
Our default setup runs GPT-5.6-Luna in Codex at maximum reasoning effort with a four-hour per-document timeout; same-model baselines retain this exact configuration unless noted otherwise.
\emph{Direct reading} instructs the model to traverse the PDF and emit JSON records under a minimal schema.
We also rerun the released implementations of OpenChemIE, ChemEAGLE, and MERMaid~\citep{fan2024openchemie,chen2025chemeagle,leong2025mermaid}, keeping OpenChemIE's native models while routing ChemEAGLE and MERMaid's vision-language calls through GPT-5.6-Luna (implementation and output-selection details appear in Appendix~\ref{app:evaluation}).

\subsection{Whole-document extraction}
\label{sec:eval-main}

\begin{table}[t]
\centering
\caption{\textbf{Reaction extraction across three input scopes.}
F1 (\%) on final annotations: D1 matches reaction structures; D2 also checks drawn conditions; D3 checks reference-required stereochemistry.
All 1,198 / 2,985 / 1,007 references remain in the denominators.
$^{\dagger}$Vision-language backbone replaced by GPT-5.6-Luna. OpenChemIE uses its task-specific PDF/image pipeline; --- denotes not evaluated.}
\label{tab:d1-main}
\small
\begin{tabular}{llrrr}
\toprule
System & Configuration & D1: documents & D2: figures & D3: R-groups \\
\midrule
OpenChemIE & Released models & 18.14 & 7.13 & 0.00 \\
ChemEAGLE & GPT-5.6-Luna backbone$^{\dagger}$ & 28.34 & 21.44 & 33.25 \\
MERMaid & GPT-5.6-Luna backbone$^{\dagger}$ & 0.00 & 4.61 & 0.00 \\
\midrule
Direct reading & GPT-5.6-Luna / Codex & \DirectFone{} & --- & --- \\
\textbf{\urea{}} & GPT-5.6-Luna / Codex & \textbf{\FullFone{}} & \textbf{\FigureFone{}} & \textbf{\RgroupFone{}} \\
\bottomrule
\end{tabular}

\end{table}

On whole-document extraction (D1), \urea{} achieves \FullFone{} F1, outperforming tool-free direct reading by \DirectGain{} points (Table~\ref{tab:d1-main}).
This gain is driven primarily by recall: \urea{} recovers 1{,}097 of the 1{,}198 references across 1{,}247 predictions, achieving 87.97 precision and 91.57 recall under the shared reference denominator (full counts and same-model comparisons appear in Appendix~\ref{app:results}).

\paragraph{Variation across articles.}
\urea{} outperforms direct reading on \DirectPaperWins{} of the 19 articles, with a paired whole-paper bootstrap 95\% confidence interval of $[\DirectCILow{}, \DirectCIHigh{}]$ points for the F1 gain (Appendix~\ref{app:paired}).

\paragraph{Variation across executions.}
Across three additional full-corpus passes per method, \urea{} achieves $85.67\pm1.44$ F1 versus $74.67\pm2.30$ for path-corrected direct reading (mean $\pm$ sample SD), an 11.01-point mean advantage.
This post-hoc analysis credits eleven unmodified files saved outside the prescribed workspace path; direct reading scores $67.08\pm1.98$ under the formal protocol.
All 114 planned document executions retain their full reference denominators.
These November passes use an updated runtime and are reported separately from the September headline; checkpoint identity across dates is unverified (Appendix~\ref{app:additional-repeats}).

Among external baselines, ChemEAGLE reaches 28.34 F1 and OpenChemIE reaches 18.14 F1 under end-to-end structural evaluation, whereas MERMaid's 271 exported entries lack reaction structures and receive zero structural matches.
Appendix~\ref{app:evaluation} separates published native-configuration scores from our reruns and details differences in references, backbones, adapters, and outputs (Table~\ref{tab:chemeagle-published}).
An additional rerun of the released ChemEAGLE codebase with its original GPT-5-mini backbone achieves 9.65 F1 on the original references and 30.17 F1 on the corrected references from the same predictions; Appendix~\ref{app:additional-chemeagle} details its settings and preserves the published 62.39 score separately.

\begin{figure}[t]
\centering
\includegraphics[width=.85\linewidth]{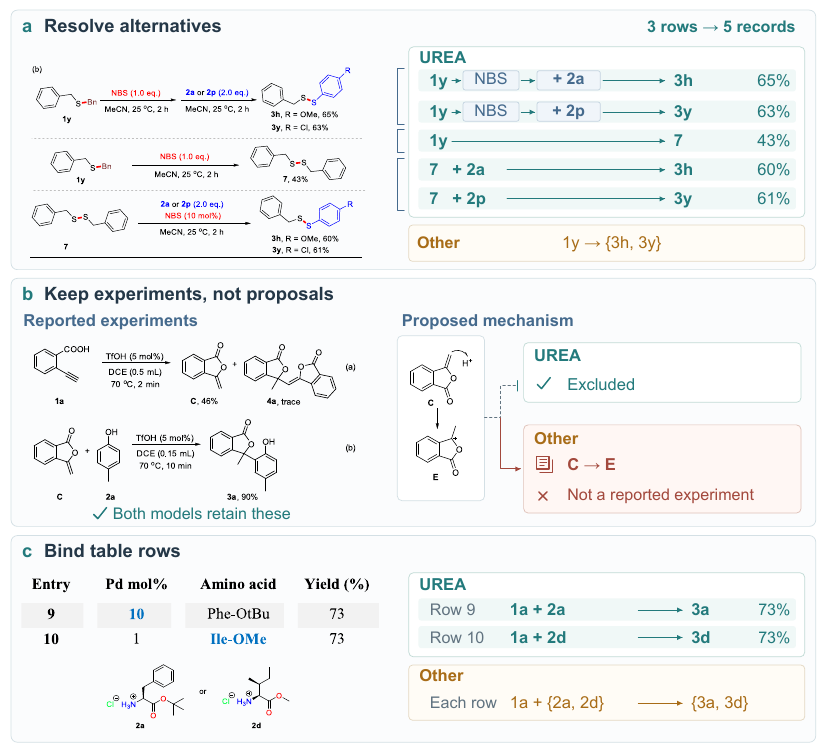}
\caption{\textbf{Reading decisions beyond molecular recognition.}
Source excerpts and label-level outputs:
(a) three rows specify five experiments; boxes order additions within each record~\citep{yang2023selective};
(b) both models retain the controls, but ChemEAGLE also exports the proposed \textbf{C}$\to$\textbf{E} arrow as an extra experiment~\citep{zhang2023tfoh};
(c) rows select different partners and products~\citep{lindman2023twochamber}.
``Other'' denotes ChemEAGLE.
``Excluded'' means omitted from experimental records.
Conditions are abbreviated; displayed table fields are rearranged, with both Pd and ligand loadings changing.
Braces denote jointly listed species.
Appendix~\ref{app:cases} provides source context and OpenChemIE comparisons.}
\label{fig:case-study}
\end{figure}

\subsection{Case studies: deciding what was actually done}
\label{sec:cases}

Figure~\ref{fig:case-study} illustrates concrete extraction decisions across the three introductory examples.

\textbf{(a) Separating alternatives while preserving operation order.}
Three scheme rows interleave sequential reagent additions, alternative coupling partners, and an isolated intermediate.
\urea{} recovers all five executed experiments while preserving step order---for example, keeping NBS addition prior to the source-selected second partner in the first two records---whereas ChemEAGLE merges alternative products and OpenChemIE leaves the branches unresolved.

\textbf{(b) Distinguishing executed reactions from proposed mechanisms.}
Although compound \textbf{C} is isolated experimentally and later depicted in a proposed mechanism, \urea{} retains only the two executed control experiments, while ChemEAGLE also exports ten proposed mechanistic transformations.

\textbf{(c) Binding each table row to its selected branch.}
\urea{} maps each of the 17 table rows to its specific amino acid partner and product, whereas ChemEAGLE attaches both alternatives to every row and OpenChemIE emits only a single header record.
In particular, rows 9 and 10 report identical 73\% yields but use different partners and Pd loadings; \urea{} captures them as distinct source-linked records via separate reaction blocks, ordered steps, and explicit compound references.

\subsection{Sensitivity to workflow instructions}
\label{sec:eval-ablation}

\begin{figure}[t]
\centering
\begin{tikzpicture}
\begin{axis}[
  urea horizontal,
  width=.64\linewidth,height=4.9cm,
  ymin=-.65,ymax=10.65,
  ytick={10,9,8,7,6,5,4,3,2,1},
  yticklabels={Full \urea{},Count instructions omitted,Ledger-free authoring,
    Render-back instruction omitted,Shared-JSON references,Direct JSON authoring,
    Render-back unavailable,Audit unavailable,Check unavailable,Medium reasoning effort},
  xlabel={Document-level F1 (\%)},
]
\addplot[fill=ureagray!65,draw=none,restrict y to domain=5:9] table[x=f1,y=y,col sep=comma]{data/ablation.csv};
\addplot[fill=ureagray!40,draw=none,restrict y to domain=2:4] table[x=f1,y=y,col sep=comma]{data/ablation.csv};
\addplot[fill=ureateal,draw=none,forget plot] coordinates {(\FullFone,10)};
\addplot[fill=ureagold,draw=none,forget plot] coordinates {(\MediumFone,1)};
\draw[black!45,densely dashed] (axis cs:\FullFone,-.5) -- (axis cs:\FullFone,10.5);
\draw[black!15] (axis cs:0,0.5) -- (axis cs:100,0.5);
\end{axis}
\end{tikzpicture}
\caption{\textbf{Extraction is sensitive to workflow instructions and tool availability.}
Dark gray bars vary the written instructions with tool access fixed; light gray bars keep the full prompt and block one named tool entrypoint; the gold bar separately changes reasoning effort from max to medium.
All use the same 19-document benchmark and full reference denominator.}
\label{fig:ablation}
\end{figure}
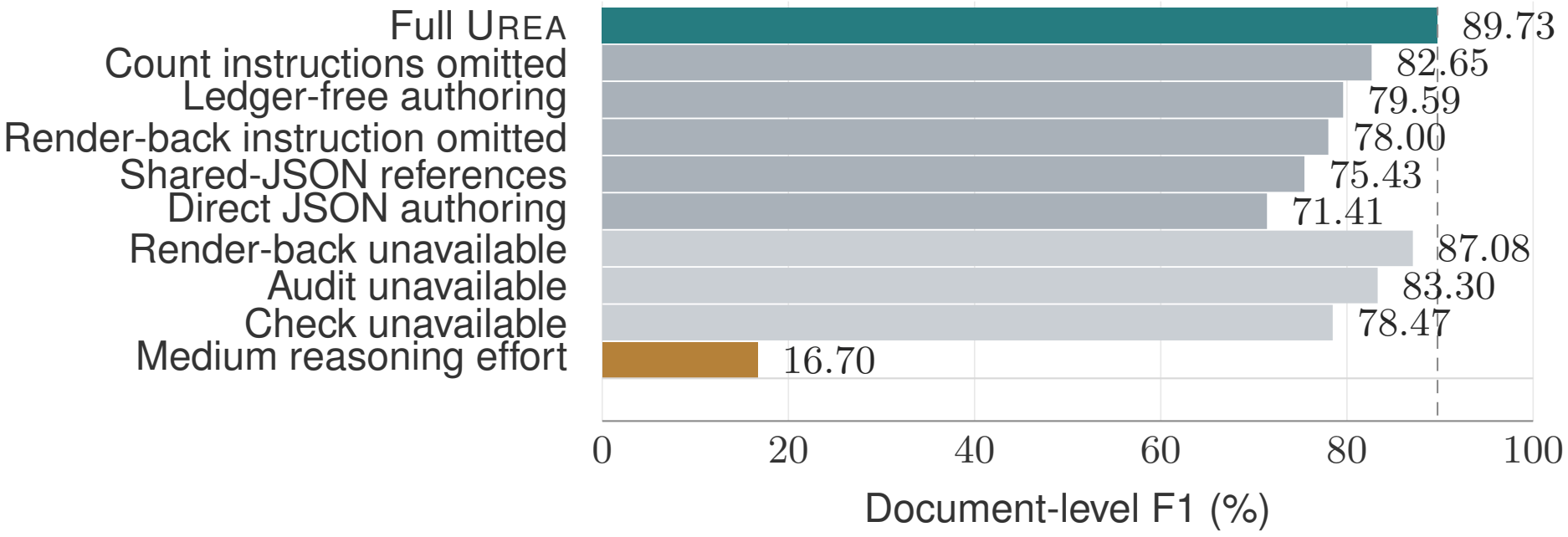

\paragraph{Instructions, representation, and runtime availability.}
Figure~\ref{fig:ablation} compares prompt-level ablations (dark bars) against runtime tool-blocking interventions under the full prompt (light bars).
Plain nested JSON yields 71.41 F1 and shared-reference JSON reaches 75.43 F1, compared with 89.73 F1 for the full row-and-ledger workflow.
Removing ledger instructions gives 79.59 F1, omitting render-back instructions gives 78.00, and omitting count reconciliation gives 82.65 (Table~\ref{tab:ablation-details}), reflecting the joint effect of representation design and authoring guidance.
Shared-JSON preserves shared-reference resolution, compilation, check/audit, render-back, and scaffold instantiation, allowing the agent to revise JSON definitions and records using the same feedback channels (Appendix~\ref{app:shared-json}).

\paragraph{Instruction and runtime interventions.}
Blocking the \texttt{check} entrypoint lowers F1 to 78.47 and blocking \texttt{audit} yields 83.30, whereas blocking the \texttt{renderback} entrypoint reaches 87.08 compared with 78.00 when its prompt guidance is omitted.
Comparing requested interventions against actual tool invocations in execution traces clarifies this gap (Appendix~\ref{app:paired}).

\paragraph{Reasoning effort is a separate execution choice.}
Switching Codex's reasoning effort from max to medium while keeping the full protocol drops F1 to \MediumFone{}, a larger shift than any prompt or tool ablation.
In a separate three-arm renderer-readiness control, pre-provisioning renderer dependencies yields 22.06 F1 at medium effort versus 81.93 at max effort (averaging 4.49 and 34.50 minutes per paper, respectively).
Pre-provisioning libraries alone shifts medium-effort F1 by only 1.08 points; Appendix~\ref{app:additional-effort} details all three arms and observed tool usage.

\subsection{Figure extraction and R-group resolution}
\label{sec:eval-figures}

\begin{figure}[t]
\centering
\begin{minipage}{\linewidth}
\includegraphics[width=\linewidth]{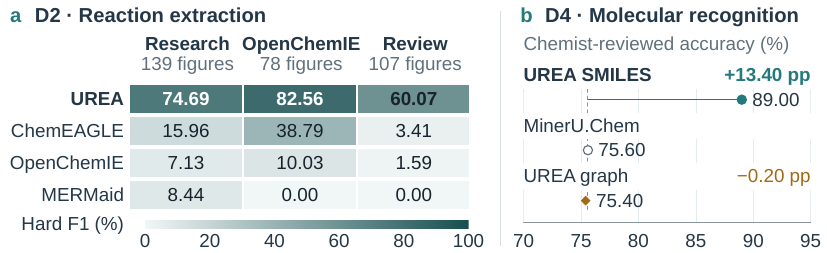}
\end{minipage}
\caption{\textbf{Reading chemistry across tasks.}
(a) D2 hard F1; 1,403 / 1,085 / 497 reference reactions.
(b) Chemist-reviewed accuracy on 500 D4 development images; missing outputs count as errors.
Dashed line: MinerU.Chem; gaps: percentage points.}
\label{fig:figure-subsets}
\label{fig:recognition}
\end{figure}

\paragraph{Tasks and scoring.}
D2 comprises 324 figures drawn from ChemEAGLE's research, OpenChemIE, and review subsets with 2,985 audited reaction references~\citep{chen2025chemeagle}, where hard matching requires matching reactants, products, and reference-designated drawn condition molecules.
D3 comprises 78 R-group figures and 1,007 instantiated reactions from OpenChemIE~\citep{fan2024openchemie}.
Both benchmarks use maximum one-to-one matching over full denominators and are evaluated separately due to partial overlap (Appendix~\ref{app:figures}).

\paragraph{Recovering complete reaction series.}
Under GPT-5.6-Luna/Codex at max effort, \urea{} achieves \FigureFone{} hard F1 on D2 and \RgroupFone{} instance F1 on D3 (Table~\ref{tab:d1-main}), outperforming all compared runs across every D2 subset (Figure~\ref{fig:figure-subsets}a).
On D2 structure-only matching, \urea{} reaches \FigureSoftFone{} F1 (Table~\ref{tab:d2-subsets}), while D3 further verifies its ability to expand shared R-group scaffolds into complete product structures (Table~\ref{tab:figure-details}).

\subsection{Beyond reaction extraction: molecular recognition}
\label{sec:eval-recognition}

For D4, adapting the reader via task-specific prompts to emit SMILES strings preserves image-grounded inspection and optional local cross-checks.
Across 500 MolRecBench-Wild development images~\citep{yang2026molrecbench}, the SMILES reader reaches \SmilesAccuracy\% chemist-reviewed accuracy (445/500 structures) compared with 75.60\% (378/500) for MinerU.Chem~\citep{yang2026mineruchem}---a \SmilesGain{}-point gain with missing outputs counted as errors (Figure~\ref{fig:recognition}b; the graph-output variant and full review protocol appear in Appendix~\ref{app:d4}).
Two non-author chemists shared the review approximately equally, with final labels following their judgments; part of this cohort informed prompt development, so we report a development-set comparison.

\subsection{Deployment across models and harnesses}
\label{sec:eval-transfer}

\begin{table}[H]
\centering
\caption{\textbf{Six high-reasoning deployments on D1.}
Docs counts usable outputs out of 19; every row retains the 1,198-reference denominator.
Each deployment uses its harness-native reasoning controls.}
\label{tab:transfer-details}
\small
\setlength{\tabcolsep}{4pt}
\begin{tabular}{lllrrrr}
\toprule
Model & Harness & Effort setting & Docs & P & R & F1 \\
\midrule
GPT-5.6-Luna & Codex & max & 19 & 87.97 & \textbf{91.57} & \textbf{89.73} \\
DeepSeek V4.1 Flash & Codex & max & 18 & \textbf{91.64} & 75.96 & 83.07 \\
DeepSeek V4.1 Flash & Claude Code & 31k budget & 19 & 80.34 & 70.62 & 75.17 \\
DeepSeek V4.1 Flash & pi & high & 17 & 91.49 & 71.79 & 80.45 \\
Qwen3.8-Flash & Claude Code & 31k budget & 19 & 77.75 & 72.04 & 74.78 \\
Qwen3.8-Flash & pi & high & 19 & 88.77 & 79.22 & 83.72 \\
\bottomrule
\end{tabular}

\end{table}

Across three model families and three agent harnesses (Table~\ref{tab:transfer-details}), \urea{} reaches 83.07 F1 with DeepSeek V4.1 Flash on Codex and 83.72 F1 with Qwen3.8-Flash on pi.

\section{Limitations and outlook}
\label{sec:limitations}
Our whole-document evaluation currently spans 19 organic-synthesis articles and their main-text PDFs; extending validation to additional publishers, Supporting Information documents, and non-organic chemistry domains remains an important next step.
In addition, high reasoning effort substantially improves extraction accuracy at the cost of longer runtimes, and our renderer-readiness control confirms that a wide performance gap persists across effort settings (Appendix~\ref{app:additional-effort}).
Improving inventory completion and source-inspection reliability under lower reasoning budgets is therefore a practical priority.
Furthermore, while our three full-corpus passes characterize execution variance within the November runtime environment, hosted model checkpoints and harness updates remain external reproducibility dependencies that future longitudinal benchmarks should address through versioned endpoints and contemporaneous controls.
Finally, because D4 evaluates molecular recognition on a development subset partially used during prompt refinement, verifying generalization on a disjoint, held-out benchmark with documented independent review remains a key priority.

\section{Conclusion}
\label{sec:conclusion}
\urea{} reframes chemical literature extraction as the incremental construction of an editable, compilable workspace.
By pairing shared chemical definitions and ordered reaction blocks with deterministic compilation, structural audits, visual render-backs, upfront inventories, and final count reconciliation, the framework connects flexible multimodal reading to verifiable records.
Whole-document evaluations, source-linked case studies, and cross-model deployments demonstrate the effectiveness of this design, while our molecular-recognition experiments show how the same image-grounded reading loop extends to standalone structure digitization.
\label{sec:conclusion-end}

\subsection*{AI use statement}
Generative AI assistants were used during this project for conceptual framing, hypothesis development and refinement, methodology and experimental-design feedback, toolchain and evaluation-adapter implementation, reference-data auditing and reformatting, error analysis, and result interpretation.
They also assisted with literature search and summarization, Chinese--English translation, manuscript drafting and editing, reference organization, and figure and table preparation.
Verification included unit tests, executed evaluation pipelines, manual comparison of cited claims against primary sources, and regeneration of quantitative artifacts from frozen snapshots.
The authors take full responsibility for the text, claims, data, and released artifacts.

\subsection*{Ethics statement}
\urea{} retains explicit source pointers in the workspace to facilitate verification and correction against primary literature.
Any downstream experimental reuse of extracted protocols requires checking the original articles and conducting independent expert assessments of chemical safety, feasibility, and dual-use risks.
Redistribution and reuse of source papers, figures, and benchmark annotations must comply with their respective publisher licenses and access terms.

\subsection*{Reproducibility statement}
Section~\ref{sec:method} and Appendix~\ref{app:implementation} specify the workspace semantics, compilation rules, and tool interfaces, while Appendices~\ref{app:prompts}--\ref{app:additional} document task prompts, execution configurations, reference curation, scoring protocols, output selection, and detailed analyses.
All quantitative tables and figures in the main text are generated from frozen reference and prediction snapshots, and Appendix~\ref{app:additional} reports the additional repeated-pass, effort-control, and baseline-rerun experiments separately.
Our primary backbone (GPT-5.6-Luna) is accessed via a public subscription endpoint, and the workflow runs end-to-end on other publicly accessible models---including DeepSeek V4.1 Flash and Qwen3.8-Flash, whose best evaluated deployments achieve 83--84 F1 (Table~\ref{tab:transfer-details}; Table~\ref{tab:model-versions} maps each display name to its recorded API identifier).
The deterministic toolchain (\texttt{compile}, \texttt{check}, \texttt{audit}, \texttt{renderback}, and scaffold instantiation) is model-independent.
Code, task prompts, audited reference annotations, evaluated outputs, and reproduction scripts will be released in a public repository (Appendix~\ref{app:prompts}).

\bibliography{references}
\bibliographystyle{preprint}

\clearpage
\appendix
\noindent\textbf{Appendix guide.}
Appendix~\ref{app:implementation} gives executable representations and tool interfaces;
Appendix~\ref{app:prompts} summarizes task prompts and execution settings;
Appendix~\ref{app:evaluation} defines datasets, reference construction, and metrics;
Appendix~\ref{app:results} reports additional results and execution analyses;
Appendix~\ref{app:d4} describes molecular recognition;
Appendix~\ref{app:cases} supplies enlarged source evidence for the case study;
and Appendix~\ref{app:additional} adds a worked execution trace, repeated runs, a reasoning-effort control, and an original-backbone ChemEAGLE rerun.

\section{Representation and tool interfaces}
\label{app:implementation}

\begin{figure}[!htbp]
\centering
\includegraphics[width=\linewidth]{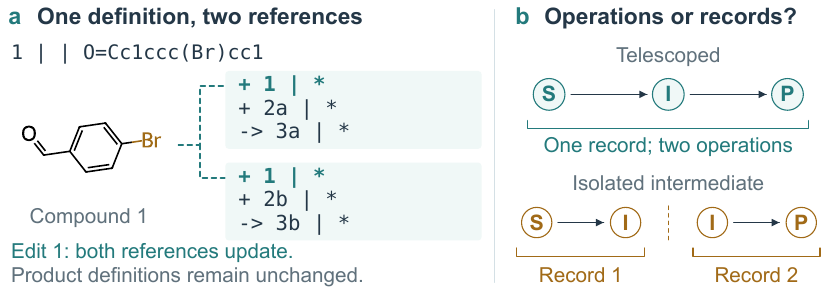}
\caption{\textbf{Two kinds of sharing, two explicit boundaries.}
(a) Dashed links bind row references to one compound definition. Editing that definition updates both references; product definitions remain separate. Snippets show label/structure fields.
(b) Substrate/intermediate/product states distinguish telescoped operations from a separately isolated intermediate.}
\label{fig:workspace-semantics}
\end{figure}

\paragraph{Execution boundaries.}
Each record represents one executed experiment and its ordered operations (Figure~\ref{fig:workspace-semantics}b).
Scope cells, optimization trials, failures, and scale-up repeats remain separate executions; repeated depictions of the same experiment are reconciled.
An isolated intermediate marks a boundary between records.

\paragraph{Executable rows and shared definitions.}
Figure~\ref{fig:workspace-semantics}a uses a five-entry ledger and two reaction blocks sharing aldehyde \texttt{1}.
An \texttt{@} starts a record, whereas \texttt{--} starts another operation.
Component cells specify label, structure, name, amount, concentration, and roles; product cells specify label, structure, yield, and stereochemical annotation.
A \texttt{*} resolves a structure or name from the ledger; missing targets produce line-numbered errors.
Condition values and yields remain strings, and components may carry several roles.

\paragraph{Paired construction and output views.}
\texttt{chem instantiate} substitutes one fragment map into both source-selected scaffolds.
Each numbered scaffold dummy and fragment dummy must have one neighbor; the tool joins these neighbors using the scaffold attachment bond, removes the dummies, and sanitizes the graph.
For example, substituting \texttt{[*]C} into \texttt{[*:1]N} and \texttt{[*:1]N=Cc1ccc(Br)cc1} gives \texttt{CN} and \texttt{CN=Cc1ccc(Br)cc1}.
Irregular rows may be authored directly.
The canonical view retains ordered operations and multi-role components.
The flat compatibility view prioritizes reactant, catalyst/ligand, solvent, then other roles; it retains the first operation's temperature/time and summarizes later conditions.
The evaluation adapter instead uses the first role and pools reactants across operations.

\paragraph{Instantiation edge cases.}
The instantiation tool rejects scaffold or fragment dummies with zero or multiple neighbors and rejects valence violations during sanitization. It preserves unspecified stereocenters; the agent authors stereochemistry from printed evidence.
For under-specified drawings, all feasible attachment sites are expanded only when the source marks a group as non-located; definite numeric repeats are expanded, indefinite ($n/m$) repeats kept once, Markush placeholders transcribed as printed.

\subsection{Shared-JSON authoring and feedback}
\label{app:shared-json}
The Shared-JSON control writes compound definitions to \texttt{compounds.jsonl}, reusable scaffolds to \texttt{templates.jsonl}, and reaction blocks to \texttt{reactions.author.jsonl}.
Its \texttt{compile-json} entrypoint uses the same label resolver as row compilation: a \texttt{*} in a component's structure or name field is resolved through its compound label.
Undefined labels, empty referenced fields, and duplicate definitions produce diagnostics.
Compilation writes canonical \texttt{reactions.v2.jsonl} and flat \texttt{reactions.jsonl} outputs; subsequent edits to shared definitions update referring records on recompilation.

The agent can call \texttt{check}, \texttt{chem audit}, and \texttt{chem renderback} on the compiled outputs, inspect the source alongside rendered structures, and revise the JSON authoring files.
Scaffold instantiation remains available, with templates maintained by the agent.
Thus both workflows support shared definitions, chemical construction, and feedback-guided revision; the compared interfaces are JSON authoring and row/ledger authoring with their respective task instructions.
In the selected Shared-JSON execution for \citet{lindman2023twochamber}, the trace records compilation, checks, audit, returned source-paired images, and later edits followed by recompilation from 51 to 55 records.
These events document use of the available feedback interfaces; the aggregate score of 75.43 F1 characterizes the complete configuration.

\subsection{Complementary feedback channels}
\label{app:feedback}
The interfaces separate executable checks from evidence inspection.
PubChem~\citep{kim2025pubchem} and optional DECIMER~\citep{rajan2023decimer} provide suggestions, with the paper authoritative.
Printed stereochemical evidence determines absolute configuration.

\texttt{compile} consumes rows and ledger definitions to produce canonical/flat records or line-numbered errors; \texttt{chem instantiate} consumes scaffolds and a fragment map to produce structures.
On compiled records, \texttt{check} reports errors/warnings (errors return failure), \texttt{chem audit} reports conflicts/inspection items, and \texttt{chem renderback} produces labeled molecular sheets.
\texttt{submit} exports flat records for a document; validation is performed through the preceding check commands.
These are subcommands of \texttt{tools/rs.py}; image inspection compares their visual outputs with the source.

\paragraph{Render-back inspection.}
\texttt{chem renderback} renders every compiled structure with RDKit, grouped by source figure into labeled sheets (record identifier, label, structure, page pointer) that the agent inspects side by side with the original.
The agent identifies discrepancies by inspecting the source--rendering pair; a visual mismatch maps to a workspace edit whose recompilation propagates to every record sharing the reference.
Structures that fail to render or sanitize are flagged as warnings with figure and entry identifiers.

\paragraph{Count-before-extract reconciliation.}
The reader tallies expected experiments per source group (scheme, table, or narrative block) before writing and reconciles compiled records against this inventory group by group at the end; a shortfall triggers a targeted re-read and missing entries are fetched back.
Omitting an experiment from \emph{both} output and tally is the known blind spot of pure counting, so the tally is taken before detailed extraction, using source groups as counting units, and cross-checked against captions and running text during audit.

\paragraph{Audit rules.}
A fixed checklist over the compiled dataset; each rule emits a \emph{conflict} (almost surely an error) or an \emph{inspection item} (legal but worth re-checking):
(i)~the same catalyst/reagent name resolving to multiple structures (conflict);
(ii)~one label pointing to different structures across records (conflict);
(iii)~duplicate reactions with identical reactant and product multisets;
(iv)~per-figure minority stereo-specification;
(v)~records lacking yields where the paper likely prints one;
(vi)~heavy-atom deficits aggregated by signature (a shared missing co-reactant is often drawn once above a table);
(vii)~an ee/dr/er annotation whose structure lacks the corresponding stereocenters (conflict; 1:1 mixtures exempt).

\begin{table}[!htbp]
\centering
\caption{\textbf{Complementary checks on twelve synthetic inputs.}
Check reports errors; Audit reports conflicts/informational items (C/I).
Inventory compares output with a reader-maintained count.
``--'' denotes a downstream check skipped after compilation failed.}
\label{tab:check-channels}
\begin{tabularx}{\linewidth}{@{}Xcccc@{}}
\toprule
Synthetic condition & Compile & Check & Audit C/I & Inventory \\
\midrule
Source-consistent control & Pass & 0 & 0/1 & Agree \\
Repeated-execution control & Pass & 0 & 0/2 & Agree \\
Unrecognized role & Reject & -- & -- & -- \\
Unresolved ledger reference & Reject & -- & -- & -- \\
Duplicate ledger label & Reject & -- & -- & -- \\
Invalid SMILES & Pass & 2 & 0/1 & Agree \\
Conflicting inline structure & Pass & 0 & 1/1 & Agree \\
Consistent positional error & Pass & 0 & 0/1 & Agree \\
Output-only omission & Pass & 0 & 0/0 & Mismatch \\
Output and inventory omission & Pass & 0 & 0/0 & Agree \\
Incorrect page pointer & Pass & 0 & 0/1 & Agree \\
Incorrect yield string & Pass & 0 & 0/1 & Agree \\
\bottomrule
\end{tabularx}

\end{table}

Table~\ref{tab:check-channels} uses the implemented tools.
Repeated executions receive an informational notice.
A consistently encoded positional isomer, wrong yield, or wrong page pointer requires source inspection; jointly omitting an execution from output and inventory also leaves counts equal.
Together, these checks guide further source inspection and revision.

\section{Prompts and reproducible execution}
\label{app:prompts}

\subsection{Task prompts and controlled interventions}
All document configurations read the main-text PDF and retain the same 19-paper denominator.
Table~\ref{tab:prompt-map} summarizes instruction changes and three runtime entrypoint interventions; other tool access remains available.
Task prompts and unified intervention diffs against the full-workflow prompt correspond to the experimental configurations mapped in Table~\ref{tab:prompt-map}.

\begin{table}[!htbp]
\centering
\caption{\textbf{What each intervention changes.} Runtime arms block a named entrypoint; medium effort reuses the full prompt.}
\label{tab:prompt-map}
\begin{tabularx}{\linewidth}{@{}p{.25\linewidth}X@{}}
\toprule
Configuration & Requested change \\
\midrule
Full workflow & Persistent ledgers; compilation, count reconciliation, audit, and render-back. \\
Direct reading & Single-pass minimal JSON; no prescribed workspace or feedback loop. \\
Shared-JSON references & Nested JSON with a shared compound table and per-record references. \\
Direct JSON & Author nested JSON; add initial inventory and retain feedback requests. \\
Ledger-free & Remove both ledgers; author inline structures, retaining instantiation. \\
Count omitted & Remove per-figure counts and final reconciliation. \\
Render-back omitted & Remove render-back requests and its tool-list mention. \\
Audit unavailable & Full prompt unchanged; block the audit command entrypoint. \\
Render-back unavailable & Full prompt unchanged; block the render-back command entrypoint. \\
Check unavailable & Full prompt unchanged; block the check command entrypoint. \\
Medium effort & Full prompt; change only the reasoning setting. \\
\bottomrule
\end{tabularx}

\end{table}
The runtime labels denote entrypoint restrictions; Table~\ref{tab:tool-behavior} records their observed returns.

\FloatBarrier
\subsection{Execution settings and artifact map}
\begin{table}[!htbp]
\centering
\caption{\textbf{Document-level execution settings.} Each selected run has a four-hour timeout and uses its harness-native reasoning controls.}
\label{tab:execution-config}
\begin{tabular}{@{}lllr@{}}
\toprule
Model & Harness & Requested reasoning & Outputs / 19 \\
\midrule
GPT-5.6-Luna & Codex & max & 19 \\
DeepSeek V4.1 Flash & Codex & max & 18 \\
DeepSeek V4.1 Flash & Claude Code & 31,000 tokens & 19 \\
Qwen3.8-Flash & Claude Code & 31,000 tokens & 19 \\
DeepSeek V4.1 Flash & pi & high & 17 \\
Qwen3.8-Flash & pi & high & 19 \\
\bottomrule
\end{tabular}

\end{table}

The primary document manifests record Docker execution and Codex CLI 0.154.0; Appendix~\ref{app:additional} specifies the subsequent November execution cohorts.
The reproducibility package organizes audited reference annotations, evaluated predictions, the vendored scorer, deterministic extraction tools, task prompts, intervention diffs, plot-ready statistics, and executable workspace examples, together with a \texttt{reproduce.py} entrypoint that regenerates all primary and follow-up score rows (47 primary rows and 14 follow-up rows, including three-pass means and sample standard deviations) from the frozen snapshots.
Claude Code's thinking budget is requested through the adapter; pi's manifests record a 272,000-token context limit and its launch scripts specify \texttt{high} reasoning.
All prompt interventions use GPT-5.6-Luna/Codex, with only the effort intervention changing \texttt{max} to \texttt{medium}.
Extraction inputs comprise the source papers and task instructions; reference annotations are isolated from the reader, and network controls are recorded per run.
Appendix~\ref{app:evaluation} defines retry selection; Appendices~\ref{app:figures} and~\ref{app:d4} specify figure- and molecule-specific execution.

\paragraph{Model versions and access dates.}
Table~\ref{tab:model-versions} pairs the recorded API identifiers with the providers' public release dates~\citep{openai2026apichangelog,deepseek2026apichangelog,alibaba2026modellifecycle}.
The selected document-level runs started on September 17--19, 2026 for the deployment configurations and September 24--25, 2026 for the full-protocol family and its interventions, all on GPT-5.6-Luna except the DeepSeek V4.1 Flash and Qwen3.8-Flash deployments (September 18, 2026).
Release dates describe public availability; the recorded identifiers resolve to provider-managed API endpoints whose underlying checkpoints can change.

\begin{table}[!htbp]
\centering
\caption{\textbf{Model identifiers and public release dates.}
For Qwen3.8-Flash, the date is the model-service launch recorded by the provider.
Official records were checked on September 23, 2026.}
\label{tab:model-versions}
\small
\begin{tabular*}{\linewidth}{@{\extracolsep{\fill}}llr@{}}
\toprule
Model & Recorded API identifier & Release date \\
\midrule
GPT-5.6-Luna & \texttt{gpt-5.6-luna} & 2026-07-09 \\
DeepSeek V4.1 Flash & \texttt{deepseek-flash} & 2026-09-10 \\
Qwen3.8-Flash & \texttt{qwen3.8-flash} & 2026-08-26 \\
\bottomrule
\end{tabular*}
\end{table}

\section{Datasets, reference construction, and metrics}
\label{app:evaluation}

\subsection{Dataset inventory and metric scope}
\label{app:metrics}
Table~\ref{tab:dataset-map} specifies the input units, targets, and matching criteria for each separately reported task.

\begin{table}[!htbp]
\centering
\caption{\textbf{Evaluation units and reference versions.} D2 and D3 have overlapping inputs; D4 evaluates molecular transcription on a development subset.}
\label{tab:dataset-map}
\begin{tabularx}{\linewidth}{@{}lp{.23\linewidth}rX@{}}
\toprule
Set & Inputs & Targets & Final reference / criterion \\
\midrule
D1 & 19 main-text PDFs & 1,198 & Source-grounded execution inventory; non-stereochemical reaction matching. \\
D2 & 324 figures & 2,985 & Research v3, OpenChemIE v4, review v2; soft and hard reaction matching. \\
D3 & 78 scope figures & 1,007 & Aligned v4; complete structures. \\
D4 & 500 molecule images & 500 & Fixed development subset; chemist-reviewed molecular transcription. \\
\bottomrule
\end{tabularx}
\end{table}
\FloatBarrier

\paragraph{What a structural match includes.}
D1 and D2 soft matching compare complete reactant and product structures after the released scorer's normalization, without stereochemistry.
D2 hard matching additionally requires reference-designated drawn condition molecules.
These scores evaluate reaction structures; yields, operation order, and free-text conditions are retained as additional output fields.
Text-based benchmarks such as ChEMU evaluate condition and yield entities and their event links~\citep{he2020chemu}; our whole-document task additionally requires binding information across schemes, tables, captions, and procedures.
The benchmarks used here supply no joint score for this complete experiment record, so structural matching is complemented by source-linked inspection of the extracted fields in Section~\ref{sec:cases}.

\paragraph{Micro-averaged reaction matching.}
For evaluation unit $u$, let $P_u$ be its predicted reactions, $G_u$ its references, and $M_u$ a maximum-cardinality one-to-one matching under the dataset's rule.
The corpus counts and micro scores are
\begin{align}
T &= \sum_u |M_u|, & N_P &= \sum_u |P_u|, & N_G &= \sum_u |G_u|, \\
\mathrm{Precision} &= T/N_P, & \mathrm{Recall} &= T/N_G, & F_1 &= 2T/(N_P+N_G).
\end{align}
Each prediction and reference contributes to at most one match.
Precision is set to zero when there are no predictions.
Empty or missing outputs contribute no matches and retain their references.
Matching is document-local for D1 and figure-local for D2/D3; corpus scores pool the resulting counts.
The exact normalization and condition reconciliation follow the protocols below.

\subsection{Source-grounded reference reconstruction}
\label{app:reference-construction}

The 19-paper D1 benchmark originally supplies 2,149 Reaxys-aligned references.
Our unit is a paper-supported execution.
For example, an upstream precursor and a final product can be linked even when the reported experiment starts from an isolated intermediate; counting both would reward an unsupported execution boundary.
We reconstruct the inventory from source evidence, reconcile repeated depictions, and correct molecular identities and label assignments while retaining distinct optimization trials, failures, and scale-ups.

All 19 documents remain. The resulting 1,198 entries comprise 516 retained, 574 reconstructed or revised, and 108 explicitly added entries.
These categories describe the entries in the final inventory.
Each entry has a document-local source identifier and page-level evidence anchor; 20 unsuccessful experiments have an empty product side where no product structure is supported.
All systems use the same corrected inventory and matcher; original references and source-linked correction logs are preserved alongside the audited inventory.

\paragraph{Audit trail of the reference inventory.}
The inventory went through audited correction rounds---a structural pass (eleven fixes), a major-graph pass (three papers' backbone and chain-length errors), an as-charged pass (complete salts, counterions, recovered substrates), and a final adjudication of salt roles and unreacted substrates---each keeping the inventory fixed in size and order, retaining the original references separately, and re-scoring all frozen cohorts uniformly.
Two aggregate checks characterize the reference revisions: the \emph{original} supplied references scored as predictions against the corrected inventory give 37.94 F1 on D1 and 99.70 on D2.
These measure agreement between reference versions under the matcher, while source-linked adjudications document the underlying corrections.
Typical adjudications differing from the database include single-``main-reactant'' entries for multi-component executions (59\% of the original corpus), duplicate product accounting across precursor variants, and executed-boundary corrections.
AI-assisted initial corrections were checked against the source articles by two non-author reviewers with chemistry training. The resulting human-verified v2m3 inventory is the final reference used for D1 scoring.

\paragraph{D1 matching.}
The released ChemEAGLE scorer (commit \texttt{995cb65}; RDKit 2025.09.5) removes stereochemistry, canonicalizes structures, normalizes eligible metal/charged structures through InChI, and finds a one-to-one reaction assignment.
We retain its reactant--condition reconciliation; the adapter uses primary roles and pools reactants across operations.
Complete-structure matching tests whether participants specify the transformation, while the full reference denominator tests coverage.

\paragraph{Output selection.}
The headline 89.73-F1 full-workflow cohort comprises one extraction per paper in a dedicated 19-paper batch, with every output included.
The four-hour limit is a per-document cap; its observed mean wall time is 37 minutes.
Other primary configurations use the latest successful output per document by manifest start time where operational retries occurred; their scores characterize those selected outputs.
Recorded contamination exclusions apply, with one scanner-source quotation retained after adjudication as a false positive.
Missing outputs retain their references and yield zero matches.
The November repetitions instead prescribe one execution per paper per pass and retain all planned executions (Appendix~\ref{app:additional-repeats}).

\paragraph{External implementations and comparison scope.}
We evaluate released implementations of OpenChemIE, ChemEAGLE, and MERMaid under the configurations below.
OpenChemIE retains its local task-specific models; ChemEAGLE and MERMaid use GPT-5.6-Luna vision-language calls through adapters (marked $^{\dagger}$).
Appendix~\ref{app:additional-chemeagle} adds a released-code ChemEAGLE rerun with its original GPT-5-mini backbone and discloses its input path, API settings, compatibility edits, and execution policy.
OpenChemIE runs locally at zero API cost; the ChemEAGLE/MERMaid reruns consume 7.14M input and 2.62M output tokens across 1{,}418 calls (API-equivalent \$4.58), the same order as one \urea{} corpus pass.
The local D1 comparisons use a common corrected reference inventory, matcher, and full denominator, with configuration-specific output-selection policies; failures and empty deliveries remain in the denominators.
OpenChemIE's published Reaxys evaluation accepts participant subsets and equivalent tautomers, and its scope benchmark evaluates a separate input setting~\citep{fan2024openchemie}; our common criterion requires complete structural recovery and coverage of the execution inventory under automatic PDF processing.

ChemEAGLE retains its code and specialized checkpoints, with vision-language calls routed to GPT-5.6-Luna through an adapter.
MERMaid also uses GPT-5.6-Luna; VisualHeist runs in the compatible ChemEAGLE environment and supplies its downstream images.
MERMaid's published accuracy concerns a 100-article, three-domain evaluation~\citep{leong2025mermaid}.
Here, SMILES attachment encounters dictionary-cleaning failures and missing optimization-key warnings; the 271 delivered entries contain no reaction structures and receive zero structural matches.
Scoring all delivered outputs measures each pipeline's end-to-end conversion under the shared task.

\paragraph{Reconciling published and rerun scores.}
Table~\ref{tab:chemeagle-published} places the available ChemEAGLE numbers side by side and distinguishes four aspects of their evaluation protocols.

\emph{(i) Reference version.}
The published D1 score of 62.39 uses the original database references; the other two columns use the corrected execution inventory.
The 37.94 reference-to-reference F1 quantifies cross-version agreement under the structural matcher.

\emph{(ii) Backbone and harness.}
On D2 the reference versions nearly coincide (99.70 reference-to-reference F1), while the adapted rerun scores 21.44 against the published native-configuration score of 76.27.
\urea{} scores 75.24 on the corrected references.
The native and adapted results provide configuration-specific reference points, with the backbone, harness, and execution protocol specified for each.
Published subset scores are 70.88/81.16/80.73 for research/OpenChemIE/review; \urea{} scores 74.69/82.56/60.07 on the corrected versions.

\emph{(iii) Output form.}
On D1, 32\% of the rerun's predictions (246 of 771) are unsubstituted R-group templates, which cannot match concrete-structure references; this is the table-form output the released pipeline produces for whole-document inputs, not a scoring artifact.

\emph{(iv) Failure retention.}
Reruns keep failed and empty deliveries in the denominators: ChemEAGLE delivers outputs for 273 of 324 D2 figures (Table~\ref{tab:figure-details}), and the references of undelivered figures count against it under our coverage policy.

Reporting these protocol dimensions preserves both the common-reference comparison and the published native-configuration context.

\begin{table}[!htbp]
\centering
\caption{\textbf{ChemEAGLE under three protocols.} Published = original references under ChemEAGLE's own backbone and harness (subset values in text); rerun = corrected references with vision-language calls routed to GPT-5.6-Luna; \urea{} = corrected references. The published column and the other two use different reference versions, disclosed rather than aligned.}
\label{tab:chemeagle-published}
\small
\begin{tabular}{lccc}
\toprule
 & Published & Rerun$^{\dagger}$ & \urea{} (corrected refs) \\
\midrule
D2 overall (hard) & \textbf{76.27} & 21.44 & 75.24 \\
D1 document-level & 62.39 & 28.34 & \FullFone{} \\
\bottomrule
\end{tabular}
\end{table}

\paragraph{Baseline coverage.}
We rerun three document-level systems end-to-end against a shared execution inventory and matcher, retaining published-configuration context in Table~\ref{tab:chemeagle-published}.
RxnCaption-VL adds a complementary diagram-parsing comparison on D2/D3 (Tables~\ref{tab:d2-subsets},~\ref{tab:figure-details}).
Its adapter converts caption-format predictions to structural records using OCSR over the predicted bounding boxes (Appendix~\ref{app:figures}); this configuration scores 0.12 hard F1 on D2 and 0.00 on D3 instances.
Together, the comparisons cover whole-document reading, reaction-diagram parsing, and molecular transcription under explicit input and output contracts.

\section{Additional results and execution analysis}
\label{app:results}

\begin{table}[!htbp]
\centering
\caption{\textbf{Complete document-level comparisons.} All rows use 1,198 references across 19 papers. The full workflow, direct reading, and intervention rows use GPT-5.6-Luna/Codex at max effort, except the medium-effort row. Docs counts selected usable outputs; ``---'' denotes an unreported count.
$^{\dagger}$GPT-5.6-Luna replaces the original vision-language backbone.}
\label{tab:d1-details}
\label{tab:ablation-details}
\small
\begin{tabular}{lrrrrr}
\toprule
Configuration & Docs & Predictions & P & R & F1 \\
\midrule
\urea{} (full) & 19 & 1,247 & 87.97 & \textbf{91.57} & \textbf{89.73} \\
Direct reading & 10 & 638 & \textbf{89.97} & 47.91 & 62.53 \\
OpenChemIE & --- & 897 & 21.18 & 15.86 & 18.14 \\
ChemEAGLE$^{\dagger}$ & --- & 771 & 36.19 & 23.29 & 28.34 \\
MERMaid$^{\dagger}$ & --- & 271 & 0.00 & 0.00 & 0.00 \\
\midrule
Count instructions omitted & 19 & 1,234 & 81.44 & 83.89 & 82.65 \\
Ledger-free authoring & 19 & 1,310 & 76.18 & 83.31 & 79.59 \\
Render-back instruction omitted & 19 & 1,261 & 76.05 & 80.05 & 78.00 \\
Shared-JSON references & 18 & 1,175 & 76.17 & 74.71 & 75.43 \\
Direct JSON authoring & 18 & 1,177 & 72.05 & 70.78 & 71.41 \\
Render-back unavailable & 19 & 1,209 & 86.68 & 87.48 & 87.08 \\
Audit unavailable & 19 & 1,263 & 81.16 & 85.56 & 83.30 \\
Check unavailable & 19 & 1,185 & 78.90 & 78.05 & 78.47 \\
Medium reasoning effort & 19 & 1,029 & 18.08 & 15.53 & 16.70 \\
\bottomrule
\end{tabular}

\end{table}

\paragraph{Interventions and deployments.}
Table~\ref{tab:prompt-map} specifies the instruction changes; the three runtime arms keep the full prompt byte-identical and block a named tool entrypoint (audit, render-back, or check).
Table~\ref{tab:tool-behavior} records the feedback actually returned under these interventions.
Direct JSON replaces the row/ledger authoring workflow; ledger-free authoring removes both ledger files while retaining symbolic instantiation.
Table~\ref{tab:transfer-details} reports six deployments, with model identifiers in Table~\ref{tab:model-versions}.
Each result characterizes its model, endpoint, and harness under the native reasoning controls in Table~\ref{tab:execution-config}.

\subsection{Paper-level robustness and observed execution}
\label{app:paired}

\begin{figure}[!htbp]
\centering
\begin{tikzpicture}
\begin{axis}[
  urea axis,name=pairedpapers,
  width=.46\linewidth,height=4.7cm,
  xmin=-3,xmax=103,ymin=-3,ymax=103,
  xtick={0,25,50,75,100},ytick={0,25,50,75,100},
  yticklabel style={font=\sffamily\footnotesize},
  xlabel={Direct-reading F1 (\%)},ylabel={Full \urea{} F1 (\%)},
  ylabel style={font=\sffamily\footnotesize},
  title={(a) Paired paper scores},
]
\addplot[black!35,densely dashed,no marks] coordinates {(0,0) (100,100)};
\addplot[only marks,mark=*,mark size=2.6pt,draw=white,line width=.4pt,
  fill=ureateal,fill opacity=.8]
  table[x=direct_f1,y=full_f1,col sep=comma]{data/per_paper.csv};
\node[anchor=north west,font=\sffamily\footnotesize,text=black!65]
  at (rel axis cs:.03,.68) {19 papers};
\end{axis}
\begin{axis}[
  urea axis,at={(pairedpapers.east)},anchor=west,xshift=1.0cm,
  width=.47\linewidth,height=4.7cm,
  xmin=-5,xmax=50,xtick={0,10,20,30,40,50},
  ymin=-.7,ymax=.9,ytick=\empty,
  xlabel={Micro-F1 gain (points)},
  title={(b) Full minus baseline},
]
\addplot[black!35,densely dashed,no marks] coordinates {(0,-.6) (0,1.6)};
\addplot[only marks,mark=*,mark size=3pt,ureateal,
  error bars/.cd,x dir=both,x explicit,error bar style={line width=1pt},
  error mark options={line width=1pt,mark size=3pt}]
  table[x=delta,y=y,x error minus=minus,x error plus=plus,col sep=comma]{data/paired_intervals.csv};
\node[anchor=south,font=\sffamily\footnotesize] at (axis cs:25,.55) {vs. direct reading};
\node[anchor=north,font=\sffamily\footnotesize,text=black!65] at (axis cs:25,-.28) {95\% paired bootstrap intervals};
\end{axis}
\end{tikzpicture}
\caption{\textbf{The whole-document advantage extends across papers.}
Left: each point pairs the selected outputs for one article; the diagonal marks equal F1.
Right: gains pool reaction counts, with 95\% percentile intervals from 10,000 paired whole-paper resamples.}
\label{fig:paired-robustness}
\end{figure}
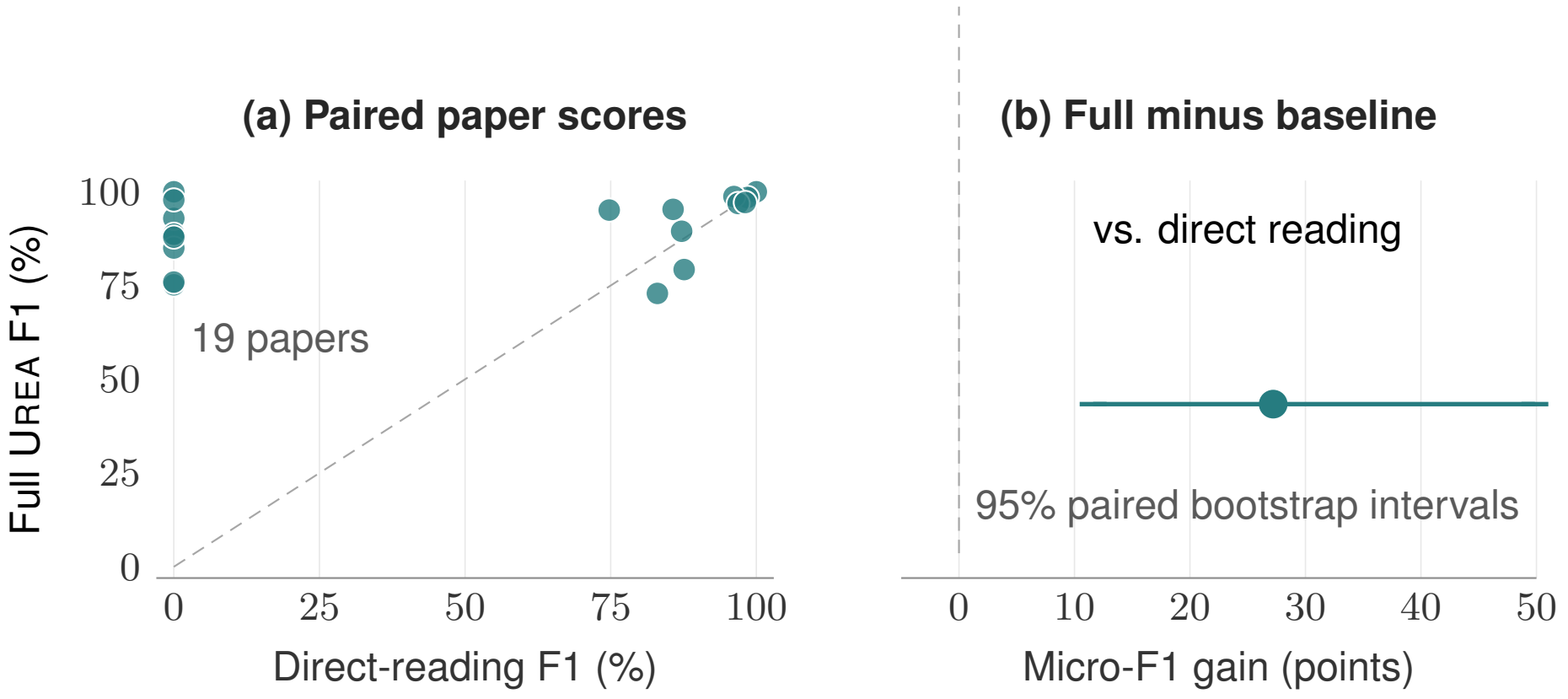

\paragraph{Paired paper-level analysis.}
We recover per-paper matched, predicted, and reference counts from the selected outputs using the frozen D1 annotations and scorer; their sums reproduce the reported scores.
Each of 10,000 bootstrap replicates (seed 20260921) resamples 19 whole papers with replacement, using identical indices for both configurations, then pools counts before computing the micro-F1 difference.
Figure~\ref{fig:paired-robustness} shows pointwise 2.5th--97.5th percentile intervals with linear interpolation.
The resampling measures variation across papers in the frozen evaluated outputs.
The full-versus-direct gain ranges from \DirectLOOLow{} to \DirectLOOHigh{} points when any one paper is omitted; paper-level outcomes are 13 wins and six losses.
The representation comparisons vary the authoring format together with its instructions.

\paragraph{Observed tool use.}
Table~\ref{tab:tool-behavior} pairs explicit tool requests with their returns across 57 selected runs in the three displayed configurations, connecting each instruction or entrypoint intervention to its observed execution.
All 19 full-protocol runs request both audit and render-back, and 18 receive render-back summaries.
The counts describe returned artifacts; visual comparison uses image inspection.

\begin{table}[!htbp]
\centering
\caption{\textbf{Observed requests and returns under instruction and entrypoint interventions.}
Entries count runs out of 19 with at least one explicit request or paired return containing the indicated summary.
The final column counts runtime dependency errors in render-back returns, including errors preceding successful retries.}
\label{tab:tool-behavior}
\small
\setlength{\tabcolsep}{4pt}
\begin{tabular}{lrrrrr}
\toprule
& \multicolumn{2}{c}{Audit} & \multicolumn{2}{c}{Render-back} & Dependency error \\
\cmidrule(lr){2-3}\cmidrule(lr){4-5}
Configuration & Request & Summary & Request & Summary & in RB return \\
\midrule
\urea{} (full) & 19/19 & 19/19 & 19/19 & 18/19 & 16/19 \\
Render-back instruction omitted & 19/19 & 18/19 & 14/19 & 1/19 & 14/19 \\
Render-back unavailable & 19/19 & 19/19 & 16/19 & 0/19 & 1/19 \\
\bottomrule
\end{tabular}

\end{table}

\paragraph{Selected-run resource use.}
Table~\ref{tab:selected-telemetry} sums selected successful runs, separating cached from uncached input; prose ratios use unrounded totals.
The full protocol completes all 19 papers for \$11.97 API-equivalent, with 87.6\% of its input tokens served from cache.

\begin{table}[!htbp]
\centering
\caption{\textbf{Descriptive telemetry for selected successful outputs.}
Token columns are in millions; Run-hours sums per-run wall time. Prose ratios use unrounded totals.
Counts exclude discarded or failed attempts.}
\label{tab:selected-telemetry}
\small
\setlength{\tabcolsep}{4pt}
\begin{tabular}{lrrrrr}
\toprule
Configuration & Runs & Output & Uncached input & Cached input & Run-hours \\
\midrule
\urea{} (full) & 19 & 1.47 & 29.94 & 211.08 & 11.80 \\
Direct reading & 10 & 0.82 & 11.18 & 94.66 & 14.14 \\
Count instructions omitted & 19 & 1.48 & 26.97 & 224.80 & 16.23 \\
Ledger-free authoring & 19 & 1.41 & 25.77 & 201.51 & 17.49 \\
Render-back instruction omitted & 19 & 1.32 & 21.20 & 162.64 & 14.49 \\
Shared-JSON references & 18 & 1.25 & 22.42 & 198.19 & 34.10 \\
Direct JSON authoring & 18 & 1.37 & 28.64 & 213.17 & 22.59 \\
Render-back unavailable & 19 & 1.37 & 20.39 & 184.55 & 9.48 \\
Audit unavailable & 19 & 1.52 & 28.04 & 225.49 & 34.69 \\
Check unavailable & 19 & 1.49 & 28.91 & 231.49 & 11.86 \\
Medium reasoning effort & 19 & 0.21 & 4.92 & 12.05 & 2.55 \\
\bottomrule
\end{tabular}

\end{table}

\paragraph{Ledger sharing statistics.}
In the selected full-protocol runs, authoring goes entirely through the ledger: all 5{,}803 structure cells across the 1{,}247 records are \texttt{*} references (zero inline SMILES) resolving to 1{,}633 distinct definitions.
Reuse is the dominant pattern: 488 definitions (30\%) serve at least two records and receive 80.0\% of the references; a shared definition serves 9.5 records on average (up to 144 for one solvent), and 148 definitions serve five or more.
A single correction updates every citing record on recompilation, concentrating review on reusable definitions.
Verification concentrates the same way: reviewing each of the 1{,}633 definitions once covers all 5{,}803 citing cells.

\paragraph{Cost, wall time, and failure accounting.}
One document costs \$0.48--0.65 API-equivalent across the max-effort configurations in Table~\ref{tab:selected-telemetry} (full protocol \$11.97 over 19 papers, \$0.63 per document; medium effort \$0.08); 87.6--90.0\% of input tokens are cache hits in those max-effort configurations (87.6\% for the full protocol, about 12.7M input tokens per document at \$0.20/M uncached, \$0.02/M cached, \$1.20/M output).
Wall time averages 37 minutes per document for the full protocol under max effort with a four-hour cap (30--114 minutes across configurations); medium effort finishes in minutes but collapses to \MediumFone{} F1.
Every input with no selected usable output stays in the reference denominator; exhausted retries and native empty or filtered outputs receive zero matches.
Cheaper public models reach 83.07 and 83.72, bounding dependence on the primary backbone.

\paragraph{Source-grounded verification.}
Compilation establishes record consistency; source inspection establishes the reading's fidelity.
Execution boundaries, page anchors, and audit checks direct that inspection to the relevant evidence.

\FloatBarrier
\subsection{Figure-level protocols and complete results}
\label{app:figures}

\paragraph{Inputs and D2 matching.}
D2 has 139 research, 78 OpenChemIE, and 107 review figures (1,403, 1,085, and 497 references); versions are research v3, OpenChemIE v4, and review v2.
D3 uses aligned v4 references (1,007 instances).
D2 and D3 share some inputs; identical image files reuse third-party inference, and byte-distinct images are processed separately.
Corrections address connectivity, labels, and evidence for stereochemistry; unavailable source articles/supporting information and unresolved semantic questions remain recorded for author review.
D2 soft matching ignores stereo; hard matching additionally requires reference-designated drawn condition molecules, while allowing extra predicted conditions.
Both retain the released ChemEAGLE role-reconciliation behavior (Table~\ref{tab:d2-subsets}).

\begin{table}[!htbp]
\centering
\caption{\textbf{D2 subset results and condition sensitivity.} Hard matching includes reference-designated drawn conditions; soft matching compares reaction structures. Overall scores pool matched, predicted, and reference counts.}
\label{tab:d2-subsets}
\small
\begin{tabular}{lrrrrr}
\toprule
& \multicolumn{3}{c}{D2 subset hard F1} & \multicolumn{2}{c}{D2 overall F1} \\
\cmidrule(lr){2-4}\cmidrule(lr){5-6}
System & Research & OpenChemIE & Review & Hard & Soft \\
\midrule
OpenChemIE & 7.13 & 10.03 & 1.59 & 7.13 & 11.57 \\
ChemEAGLE & 15.96 & 38.79 & 3.41 & 21.44 & 23.52 \\
MERMaid & 8.44 & 0.00 & 0.00 & 4.61 & 9.73 \\
RxnCaption-VL & 0.26 & 0.00 & 0.00 & 0.12 & 0.12 \\
\urea{} & \textbf{74.69} & \textbf{82.56} & \textbf{60.07} & \textbf{75.24} & \textbf{78.47} \\
\bottomrule
\end{tabular}

\end{table}

\paragraph{Execution and adapters.}
\urea{} uses GPT-5.6-Luna/Codex at max effort with a one-hour figure timeout and its ledgers, instantiation, compilation, and checks.
External pipelines allow 30 minutes per attempt and two attempts, selecting the first format-valid completion; native empty/filtered outputs count as complete.
\urea{} follows the document output-selection policy above.
External runs allow only model-inference network traffic; \urea{}'s controls are recorded per run.
ChemEAGLE retains specialized checkpoints with GPT-5.6-Luna vision-language calls.
OpenChemIE uses native image recognition, coreference, and R-group substitution without PDF text/tables.
MERMaid retains filtering and SMILES postprocessing; external PubChem is disabled, with local dictionary/name fallbacks retained.
RxnCaption-VL runs its released detection and captioning weights unchanged; its adapter crops the source image at each predicted bounding box and reads the structure with the same OCSR used above.
Adapters preserve the delivered structures, including invalid strings and placeholders.

\paragraph{Coverage and reaction output.}
Table~\ref{tab:figure-details} separates delivery from matching; missing figures remain in all denominators.
Three \urea{} D2 outputs are empty.
MERMaid returns 268 empty D2 outputs and filters out all D3 outputs; 98 of OpenChemIE's 101 D3 candidates retain placeholders.

\paragraph{Error decomposition.}
The drawn-condition requirement accounts for the D2 soft-to-hard gap: dropping this requirement raises overall F1 from 75.24 to 78.47 (Table~\ref{tab:d2-subsets}); 93 soft matches fail hard matching on drawn conditions (49 in the research subset).
On D3, stereochemistry is a small residual: of 784 connectivity-level matches, 614 agree exactly, 135 add stereochemistry where the reference is silent, and 35 fail (12 omitting reference-specified centers, 23 conflicting); 126 of the 170 stereo-differing pairs differ on double-bond geometry alone.

\paragraph{Native OpenChemIE benchmark.}
We also attempted \urea{} on OpenChemIE's native R-group benchmark as released: 78 single figures under figure-only prompts, scored by the paper's exact-match metric, reimplemented and validated by regenerating the released pipeline (precision reproduces within 1.4 points).
We do not report scores from this benchmark.
The released references specify 385 double-bond configurations, of which our conservative text-evidence audit of the same figures retains 38 (347 lack verifiable E/Z support), and the reported 69.5 F1 is not reproducible with the currently released pipeline, which returns no reactions for 17 of 78 figures (62.6 on regeneration): absolute scores there mix reference errors with reading errors and cannot be read as task performance.
All system comparisons therefore use the corrected references (Table~\ref{tab:figure-details}).

\begin{table}[!htbp]
\centering
\caption{\textbf{Complete figure-level counts and final scores.} Outputs counts delivered figure outputs, including empty outputs. Scores measure reaction extraction on D2 and instantiated reactions on D3. All references remain in the denominator.}
\label{tab:figure-details}
\small
\begin{tabular}{lrrrrrr}
\toprule
System & Outputs & Predictions & Matched & P & R & F1 \\
\midrule
\multicolumn{7}{l}{\textbf{D2: hard matching (324 figures; 2,985 references)}} \\
\addlinespace[2pt]
OpenChemIE & 324 & 438 & 122 & 27.85 & 4.09 & 7.13 \\
ChemEAGLE & 273 & 2,024 & 537 & 26.53 & 17.99 & 21.44 \\
MERMaid & 324 & 530 & 81 & 15.28 & 2.71 & 4.61 \\
RxnCaption-VL & 323 & 367 & 2 & 0.54 & 0.07 & 0.12 \\
\urea{} & 324 & 2,778 & 2,168 & \textbf{78.04} & \textbf{72.63} & \textbf{75.24} \\
\midrule
\multicolumn{7}{l}{\textbf{D3: instances (78 figures; 1,007 references)}} \\
\addlinespace[2pt]
OpenChemIE & 78 & 101 & 0 & 0.00 & 0.00 & 0.00 \\
ChemEAGLE & 57 & 593 & 266 & 44.86 & 26.42 & 33.25 \\
MERMaid & 78 & 0 & 0 & 0.00 & 0.00 & 0.00 \\
RxnCaption-VL & 78 & 78 & 0 & 0.00 & 0.00 & 0.00 \\
\urea{} & 78 & 1,018 & 749 & \textbf{73.58} & \textbf{74.38} & \textbf{73.98} \\
\bottomrule
\end{tabular}

\end{table}

\FloatBarrier
\section{Molecular-recognition development study}
\label{app:d4}

Section~\ref{sec:eval-recognition} and Figure~\ref{fig:recognition}b compare graph-output and direct-SMILES readers with MinerU.Chem~\citep{yang2026mineruchem} on 500 MolRecBench-Wild development images~\citep{yang2026molrecbench}.
The variants differ in both output representation and task-specific prompts.

\begin{table}[!htbp]
\centering
\caption{\textbf{Molecular-recognition counts underlying Figure~\ref{fig:recognition}b.} The common denominator is 500 development images under chemist review; $^{\dagger}$missing/unusable outputs count as errors.}
\label{tab:d4-human}
\small
\begin{tabular}{lrrr}
\toprule
System & Correct / 500 & Missing$^{\dagger}$ & Accuracy (\%) \\
\midrule
MinerU.Chem & 378 & 0 & 75.60 \\
\urea{} (graph variant) & 377 & 7 & 75.40 \\
\urea{} (SMILES variant) & 445 & 8 & \textbf{89.00} \\
\bottomrule
\end{tabular}

\end{table}

Sampling from the 5,024-image local snapshot is stratified by benchmark subset and MinerU.Chem's released graph/SMILES outcome categories; seed selection targets those full-snapshot proportions.
The final SMILES prompt requests one image-grounded transcription, permits at most one zoom or DECIMER check, and writes one JSON record directly.
Generic labels and indefinite repeats use the task's normalization rules.
The adaptation transfers image-grounded reading to single-molecule transcription.

Source images are inspected alongside predictions or visualizations, with one final correctness label recorded per item.
Two chemists outside the author team divided the review approximately equally.
Where their assessments differed from the initial labels, the assigned reviewer's judgment determined the final label, including predictions initially marked correct that the reviewer judged incorrect.
Table~\ref{tab:d4-human} retains all 500 images, including seven graph and eight SMILES failures.
Some images informed prompt development; the 13.40-point advantage is a development-set comparison.
A disjoint held-out evaluation remains the next test of generalization.

\FloatBarrier
\section{Case-study evidence}
\label{app:cases}

The following unmodified excerpts support Figure~\ref{fig:case-study}.
We verified external systems' raw reactant/product lists against their adapted D1 predictions.

\begin{figure}[!htbp]
\centering
\includegraphics[width=.88\linewidth]{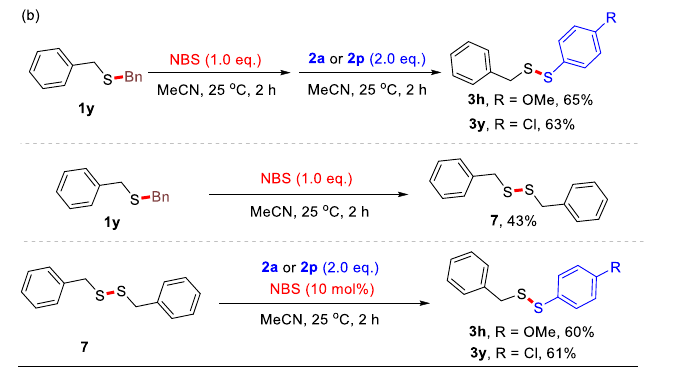}
\caption{\textbf{Alternative partners and sequential operations.} Scheme~2(b) of \citet{yang2023selective} (PDF p.~7): three rows encode five executions; \urea{} records 94--98 retain the branches and isolated intermediate \textbf{7} (Figure~\ref{fig:case-study}a). ChemEAGLE and OpenChemIE each export three records; both retain the separate preparation of \textbf{7}.}
\label{fig:case-context}

\bigskip
\includegraphics[width=.88\linewidth]{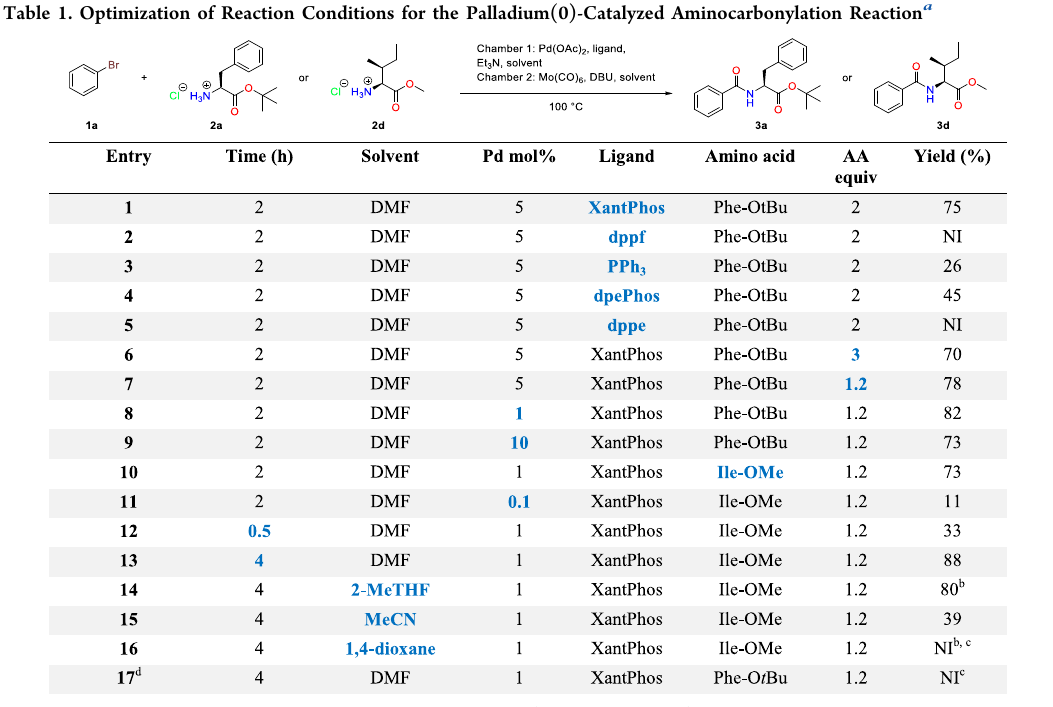}
\caption{\textbf{Row-specific alternatives.} Table~1 of \citet{lindman2023twochamber} (PDF p.~2). Rows 1--9 and 17 select \textbf{2a}/\textbf{3a}; rows 10--16 select \textbf{2d}/\textbf{3d}. Rows 9/10 share 73\% yield but differ in partner and Pd loading (Figure~\ref{fig:case-study}c).}
\label{fig:case-context-c}
\end{figure}
\FloatBarrier

\clearpage
\subsection{Executed controls versus proposed transformations}
In \citet{zhang2023tfoh}, PDF p.~4 reports isolation and characterization of \textbf{C}; Scheme~6 (p.~6) shows its formation (46\%, with trace \textbf{4a}) and conversion with \textbf{2a} to \textbf{3a} (90\%).
Scheme~7 below instead proposes paths through \textbf{A}--\textbf{G}.
\urea{} retains the two controls (records 65--66) and excludes the proposed transformations in Scheme~7.
ChemEAGLE retains both controls plus ten mechanism records; OpenChemIE exports 19 mechanism records from overlapping detected regions.
The experimental context establishes the role of each transformation.

\begin{figure}[!htbp]
\centering
\includegraphics[width=\linewidth,height=.68\textheight,keepaspectratio]{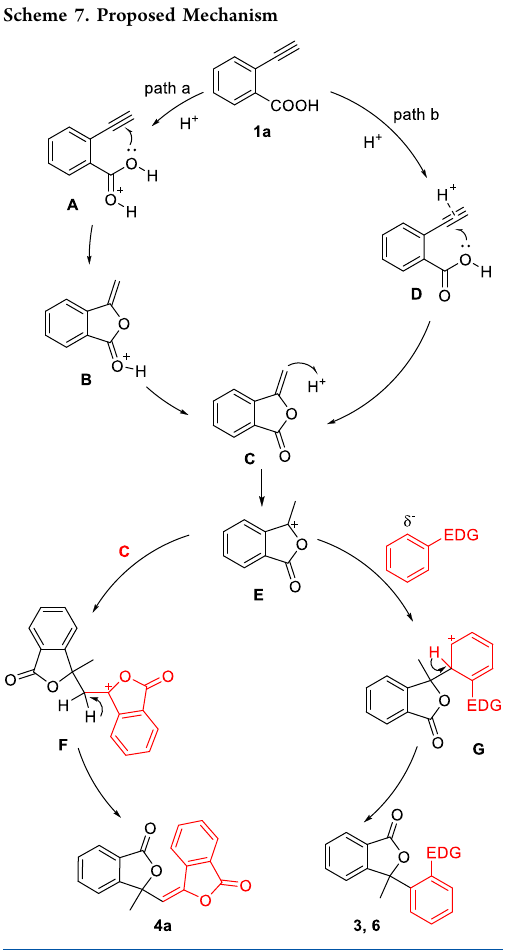}
\caption{\textbf{Experimental context distinguishes controls from mechanistic proposals.} Unmodified Scheme~7 of \citet{zhang2023tfoh} (PDF p.~7). Executed controls appear separately in Scheme~6 and Figure~\ref{fig:case-study}b.}
\label{fig:case-context-b}
\end{figure}
\FloatBarrier

\clearpage
\section{Additional execution evidence and controlled analyses}
\label{app:additional}

\subsection{Worked example: source inspection and workspace revision}
\label{app:additional-case}

\begin{figure}[p]
\centering
\textbf{(a) Before revision: source and initial renderback}\par\smallskip
\includegraphics[width=\linewidth]{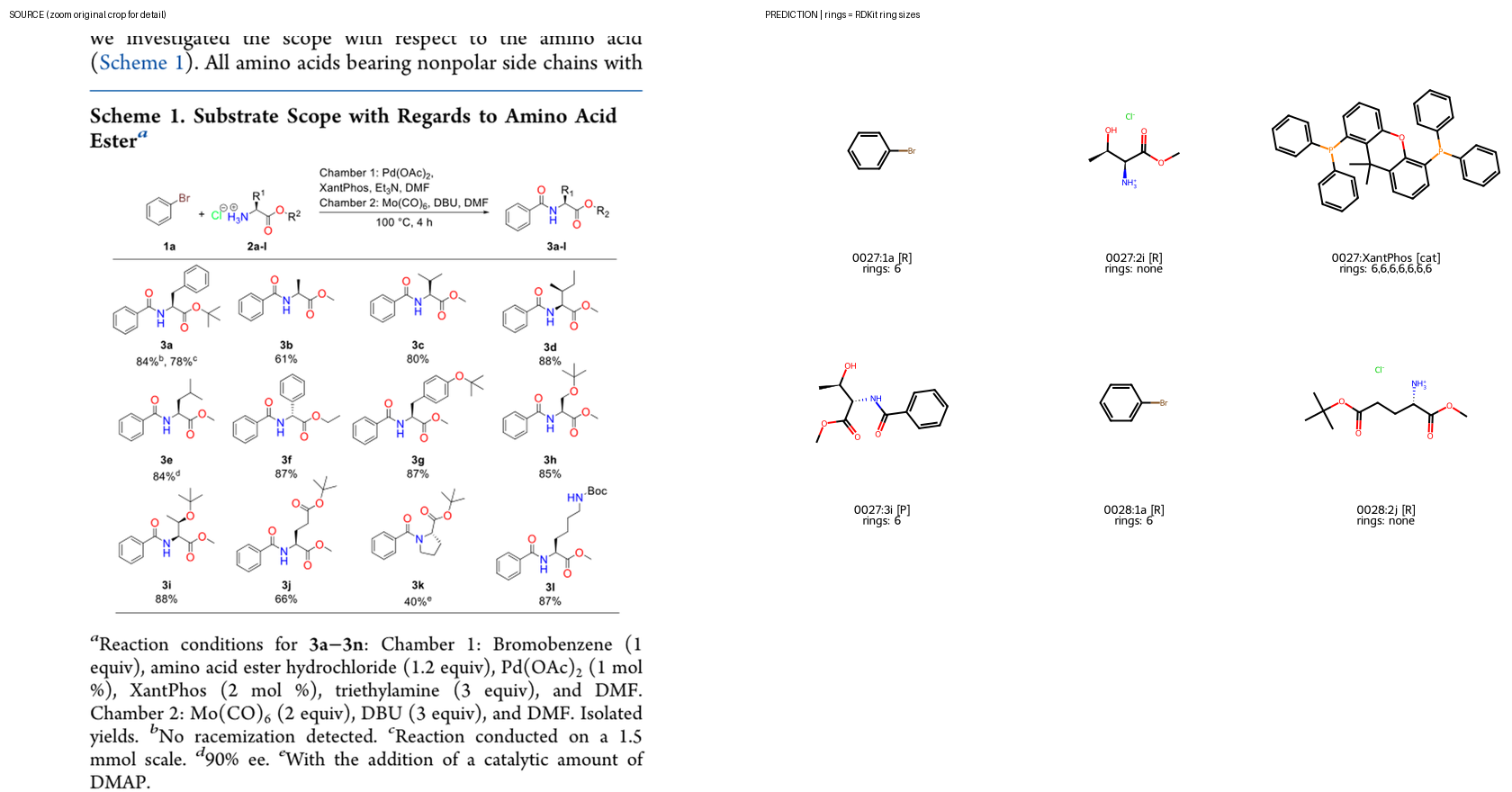}
\par\medskip
\textbf{(b) After revision: source and corrected renderback}\par\smallskip
\includegraphics[width=\linewidth]{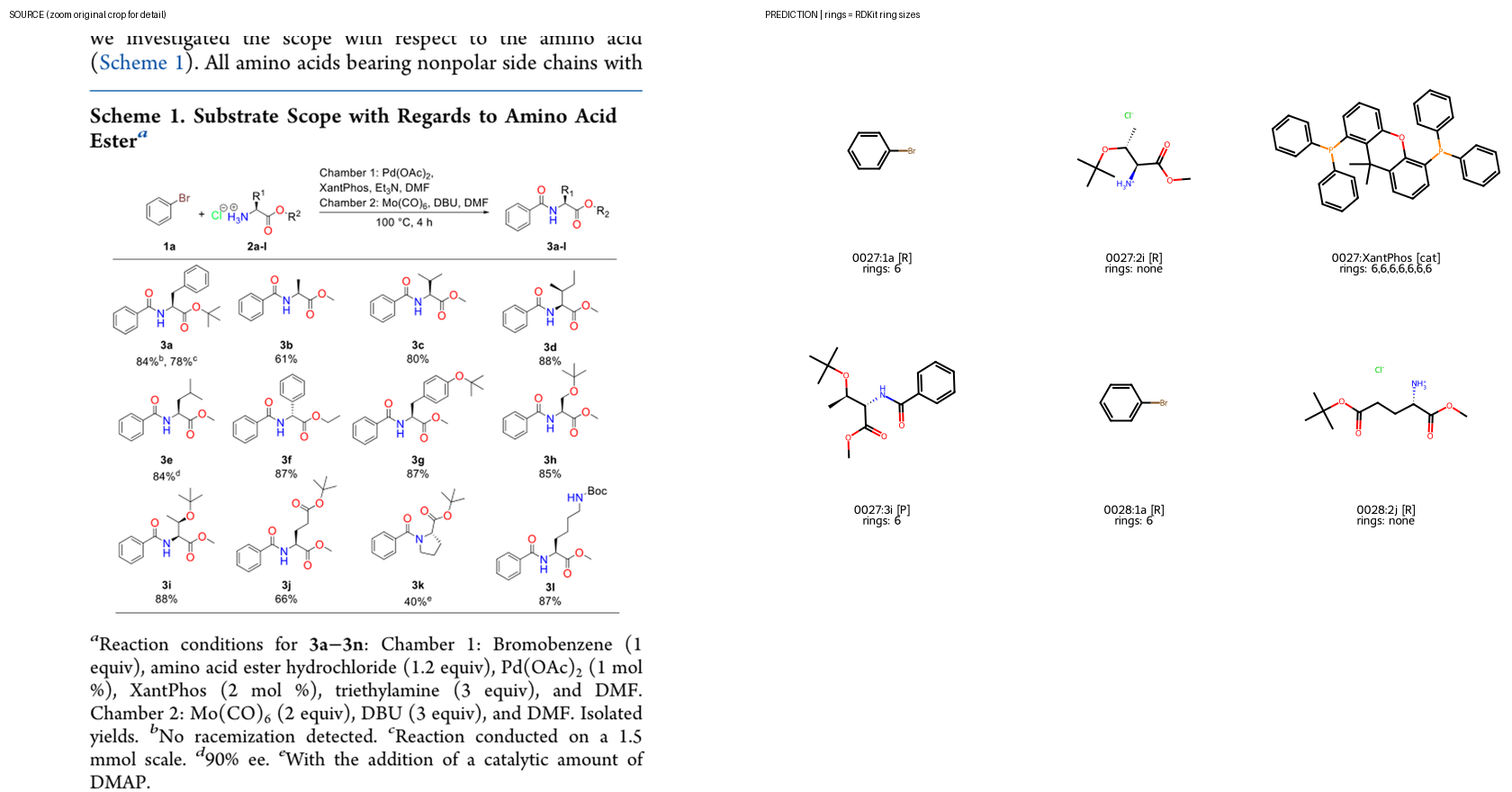}
\caption{\textbf{Source-grounded correction in an existing execution.}
Original tool-return images for Scheme~1 of \citet{lindman2023twochamber}, with the source on the left and the workspace rendering on the right.
The initial structure of \textbf{3i} omits its O-tert-butyl group; the later rendering reflects the corrected shared definition.
Both substrate \textbf{2i} and product \textbf{3i} were edited, affecting one final reaction.
The figures preserve the historical returned images, including their original layout.}
\label{fig:renderback-revision}
\end{figure}

Section~\ref{sec:method} introduces \emph{inventory $\to$ author $\to$ compile/check $\to$ inspect/revise}.
Here we trace the last three steps in an existing full-workflow execution on \citet{lindman2023twochamber} (DOI: \texttt{10.1021/acs.joc.3c00972}).
Scheme~1 on PDF page~3 depicts the O-tert-butyl group of product \textbf{3i}; the product name on page~5 also specifies it.
Figure~\ref{fig:renderback-revision} reproduces the original image returns from the execution.

\paragraph{Author and compile/check.}
The initial shared definitions for substrate \textbf{2i} and product \textbf{3i} encoded free hydroxyl side chains.
Compilation produced 58 records; structural checking returned zero errors and four yield-format warnings, while the audit returned zero conflicts and 46 informational items.
These diagnostics establish properties of the encoded records; comparison with the source supplies the evidence for the protecting group.

\paragraph{Inspect/revise.}
The agent received source-paired renderings, then revised both definitions from the side-chain fragment \texttt{[C@H](O)C} to \texttt{[C@H](OC(C)(C)C)C}.
The first editing request encountered an unavailable \texttt{python} command; a subsequent request completed the edits and recompilation again produced 58 records.
A later renderback request returned the corrected source-paired image for inspection.
The final record \texttt{scheme1/0027} uses the corrected definitions and retains the reported yield of 88\%.

\paragraph{Evidence and scope.}
The final canonical output matches the frozen evaluation snapshot by SHA-256.
The images are exact PNG bytes from the original tool returns; the trace hash was registered retrospectively during post-run inspection.
This purposively selected case illustrates correction of two definitions used by one final reaction.
Our inspection concerns the missing protecting group; the case provides an observable revision sequence, with repair frequency and causal F1 impact left to a dedicated evaluation.

\FloatBarrier

\subsection{Repeated whole-document executions}
\label{app:additional-repeats}

\paragraph{Design and selection.}
Each method received three full-corpus passes over all 19 papers, totaling 114 document executions.
Both methods use the GPT-5.6-Luna alias at max effort, Codex CLI 0.159.3, a common frozen runtime and scoring configuration, and their respective original task prompts.
The four-hour per-document cap, 272,000-token context window, 250,000-token compaction limit, fast service tier, and controlled-network policy \texttt{restricted-pubchem-v1} are shared.
Each pass retains all 1,198 references; formal protocol failures contribute empty predictions.
The execution policy fixes one run per paper per pass and retains all outcomes.

\begin{table}[!htbp]
\centering
\caption{\textbf{Three full-corpus passes per method.} F1 (\%) and sample SD across passes. Path-only is a post-hoc analysis of the same direct-reading executions.}
\label{tab:additional-repeats}
\small
\begin{tabular*}{\linewidth}{@{\extracolsep{\fill}}lrrrr@{}}
\toprule
Method & Pass 1 & Pass 2 & Pass 3 & Mean $\pm$ SD \\
\midrule
\urea{} & 86.63 & 84.02 & 86.37 & $\mathbf{85.67\pm1.44}$ \\
Direct reading, path-only & 72.42 & 74.57 & 77.02 & $\mathbf{74.67\pm2.30}$ \\
Direct reading, formal & 64.86 & 67.74 & 68.65 & $67.08\pm1.98$ \\
\bottomrule
\end{tabular*}
\end{table}

\paragraph{Counts and path sensitivity.}
\urea{} delivers 57 accepted outputs, with matched/predicted counts of 1,069/1,270, 1,007/1,199, and 1,068/1,275 across the three passes.
Direct reading delivers 46 formally accepted outputs (15, 15, and 16), with counts of 669/865, 674/792, and 749/984.
The remaining eleven executions wrote valid files to the run root instead of the prescribed workspace path.
The post-hoc path-only analysis credits all eleven unchanged files through the same adapter and matcher, keeping the complete reference denominator and all originally accepted outputs.
The resulting counts are 844/1,133, 846/1,071, and 900/1,139.
\urea{}'s mean advantage is 18.59 F1 points under the formal protocol and 11.01 under the path-only analysis, computed from unrounded values.

\paragraph{Temporal and statistical scope.}
\urea{} ran on November~11 and direct reading on November~12; pass indices describe separately executed batches.
The sample SD uses three corpus-level F1 values, whereas the bootstrap in Appendix~\ref{app:paired} resamples papers within fixed outputs.
The historical 89.73-F1 result remains a separate September cohort.
That cohort used CLI 0.154.0; the November runtime also includes changes to the launcher, network isolation, and tool wrapper shared by the two repeated configurations.
Hosted checkpoint identity across these dates is unverified.
These results establish execution variability and a workflow advantage in the recorded November environment.

\subsection{Reasoning effort and renderer readiness}
\label{app:additional-effort}

The control uses three arms, each with one 19-paper pass, for 57 executions with all papers included.
The arms share the Luna alias, full-workflow prompt, chemistry tools, and scorer.
Renderer readiness exposes existing read-only libraries through \texttt{LD\_LIBRARY\_PATH} at launch; tool invocation remains the agent's choice.
For each paper, the three arms launch together when slots are available, using a frozen rotated order.

\begin{table}[!htbp]
\centering
\caption{\textbf{Effort and renderer-readiness control.} Time is mean wall minutes per paper. Render counts papers with a request / generated image / returned image (out of 19).}
\label{tab:additional-effort}
\small
\begin{tabular*}{\linewidth}{@{\extracolsep{\fill}}llrrr@{}}
\toprule
Effort & Renderer libraries & F1 & Time & Render \\
\midrule
Medium & Existing setup & 20.99 & 4.34 & 5 / 0 / 0 \\
Medium & Ready at launch & 22.06 & 4.49 & 5 / 5 / 4 \\
Max & Ready at launch & 81.93 & 34.50 & 19 / 19 / 19 \\
\bottomrule
\end{tabular*}
\end{table}

Matched/predicted counts are 238/1,070, 249/1,059, and 1,025/1,304, respectively, against 1,198 references.
Provisioning renderer libraries changes medium-effort F1 by 1.08 points; max exceeds medium by 59.87 in the ready environment.
The existing-setup arm has renderer-library errors on five papers, versus zero in both ready arms.
An image-return count requires an actual returned image block; it measures delivery of visual evidence to the agent.
The observed effort gap persists with renderer dependencies available, alongside substantially greater runtime and verification activity at max effort.
Each arm has one corpus pass; estimates of run-level variance, an effort-by-readiness interaction, and the causal contribution of visual feedback require further contrasts.

\paragraph{Shared-definition revision.}
In the max-effort run for DOI \texttt{10.1021/acs.orglett.3c01437}, inspection of Schemes~3--4 on PDF page~3 is followed by a correction of compound \textbf{4}, from \texttt{OC1CSCC(O)S1} to \texttt{OC1CSC(O)CS1}, and recompilation.
The corrected definition is used in 34 final records.
This trace illustrates how a shared edit reaches multiple records; the aggregate effort comparison evaluates the complete execution setting.

\subsection{ChemEAGLE: released-code, original-backbone rerun}
\label{app:additional-chemeagle}

\paragraph{Input path and source alignment.}
We execute the released PDF example at commit \texttt{506492ab}: VisualHeist-large generates automatic figure/table crops from each authorized PDF, then the cloud \texttt{ChemEagle(img\_path)} entrypoint processes each image.
Source comparison covers 84 files, including eight prompts.
The paper's additional full-text Markdown integration lies beyond this released executable path.
Table~\ref{tab:additional-chemeagle-protocol} records the implemented settings and relevant distinctions from the paper or README defaults.

\begin{table}[!htbp]
\centering
\caption{\textbf{Configuration of the original-backbone rerun.} These settings define a released-code execution with disclosed adaptations.}
\label{tab:additional-chemeagle-protocol}
\small
\begin{tabularx}{\linewidth}{@{}lX@{}}
\toprule
Dimension & Executed configuration \\
\midrule
Model and API & GPT-5-mini via an OpenAI-compatible API gateway in place of the Azure client. Responses report \texttt{gpt-5-mini-2025-08-07}; identity is provider-reported. \\
Observers & Plan and action observers enabled following Methods~4.5; the README entrypoint defaults both to false. \\
Sampling & Temperature and reasoning effort omitted as in the released GPT-5-mini calls; Methods~4.7 reports temperature 0. \\
Compatibility edits & Three files: cached BioBERT identifier; two missing API-key parameter declarations; bounding-box list indexing when \texttt{bbox\_id} is absent; current PubChem \texttt{ConnectivitySMILES} response field. \\
Runtime & CPU; 90 minutes and 1,000 model calls per paper; 16,384 completion tokens per request. New-call budget gates: \$5/paper and \$12 total (OpenAI-equivalent). Native internal retries retained; inference SDK retries set to zero. \\
Chemical services & Native OPSIN, PubChem, and CIR lookups through logged, allowlisted channels; one connection/read retry. HTTP misses preserve native handling. \\
Evaluation & Same predictions and frozen structural matcher on both reference versions, using each version's parser/component policy. All 19 papers retain their denominator. \\
\bottomrule
\end{tabularx}
\end{table}

\paragraph{Outcomes and reference versions.}
Across 155 generated images, 127 produce JSON and 28 end in native pipeline errors: 25 \texttt{IndexError}, two \texttt{KeyError}, and one \texttt{TypeError}.
The 691 predictions produce 137 matches against the original 2,149 references and 285 against the corrected 1,198 references (Table~\ref{tab:additional-chemeagle}).
All 1,924 model responses returned HTTP 200 and the provider-reported model identifier above.
The published 62.39 F1 on original references~\citep{chen2025chemeagle} remains a separate result; Table~\ref{tab:chemeagle-published} retains the primary Luna-adapted comparison.
This rerun specifies the behavior of the released executable path under the disclosed settings; attributing the gap to an individual configuration difference requires a separate controlled comparison.

\begin{table}[!htbp]
\centering
\caption{\textbf{Identical ChemEAGLE predictions scored on two reference inventories.} Precision, recall, and F1 are percentages. All failures remain in the reference denominator.}
\label{tab:additional-chemeagle}
\small
\begin{tabular*}{\linewidth}{@{\extracolsep{\fill}}lrrrr@{}}
\toprule
References & Count & Precision & Recall & F1 \\
\midrule
Original & 2,149 & 19.83 & 6.38 & 9.65 \\
Corrected & 1,198 & 41.24 & 23.79 & 30.17 \\
\bottomrule
\end{tabular*}
\end{table}

\clearpage
\paragraph{Completion and service accounting.}
Seven completed papers were retained under frozen artifact hashes and service-return/downstream-graph checks; the remaining twelve were extracted once.
The first paper's scores had already been observed, while the other six were scored after retention.
The retention rule uses service evidence and preserves the original outputs and failure receipts.
There were 3,481 chemical lookups, including 27 historical policy denials and 68 recorded transport errors.
The retained prefix contains 39 individually reconciled anomalies: five helper-response cases, 27 CIR dot queries, and seven connection-error cases.
The denied query URLs were reconstructed from adjacent lookup records; current replay preserved the downstream no-fragment result.
This reconstruction is distinguished from the historical observations, whose raw denied URLs were absent from the logs.
A later transient service outage was followed by positive service controls and documented recovery before the final queued paper was launched.
All generated-image outcomes and their full reference denominators remain included.

\end{document}